\documentclass{openrsi_report}

\renewcommand{\method}{\scname{R}{ed}RSI-RL}

\title{\method: Recursive Self-Improvement of\\
Post-Training Infrastructure via\\
Memory-Driven Evolving Workflows and Runtime Co-Design}

\authorline{RedRSI Team, RAI Studio$^\ast$}
\date{December 11, 2026}
\website{https://github.com/redai-studio/RedRSI-RL}
\runningtitle{Recursive Self-Improvement of Post-Training Infrastructure via Memory-Driven Evolving Workflows and Runtime Co-Design}

\abstract{%
Recursive self-improvement (RSI) via coding agents offers a promising paradigm for automating the continuous engineering iteration of ML infrastructure. In our production post-training and reinforcement learning (RL) infrastructure---where distributed training (Megatron-LM), rollout sampling (SGLang), asynchronous orchestration (Ray), and online weight synchronization are tightly coupled---deploying coding-agent RSI on real multi-GPU RL workloads exposed two practical bottlenecks in our production runs: (1) static workflows and stateless runs struggle as bottlenecks shift across tasks and stages, while serial agents leave GPUs idle and uncoordinated parallel agents collide on shared code; and (2) binding operators and parallelism configurations to static launches wastes $34\%$--$86\%$ of trial time on cold restarts and prevents live adaptation as sequence lengths and rollout loads drift mid-training. Guided by these observations, we introduce \method, an algorithm--system co-designed RSI framework that unifies: (i) \emph{memory-driven self-evolving multi-agent workflows}, which maintain persistent cross-run infrastructure and RSI orchestration memory to autonomously plan task stages, enforce guarded verification, and dynamically allocate parallel specialist agents across disjoint code scopes and GPU slices; and (ii) \emph{in-engine hot-tuning}---testing candidate operators or configurations directly inside a running job to verify speed and memory gains before deciding whether to keep them---which avoids full-job restarts via multi-tier state residency while supporting online RL rollout co-adaptation ($1.12\times$ vs.\ static and $1.55\times$ vs.\ cold search on 3-stage SFT; $6.09\times$ wall-clock speedup on a 320-step MoE curriculum). Evaluated across four post-training scenarios on 24 GPUs, \method\ consistently outperforms \texttt{InfraRSI} and \texttt{Codex(/goal)}, notably reaching $1.34\times$ ($46.8\%$ \texttt{Train MFU}) on production $8{\times}\text{H800}$ RL (\texttt{DAPO}), $1.53\times$ on \texttt{Clip-Cov}, and $3.18\times$ higher throughput on \texttt{Inkling-2-Mini}. Moreover, extending \method\ beyond infrastructure acceleration to autonomous data construction and filtering inside the training loop lifts \texttt{Qwen3-0.6B} closed-book QA accuracy to $36.92\%$ Val F1 ($6.52\times$).%
}

\begin{document}
\emergencystretch=3em

\maketitle
\begingroup
\makeatletter
\long\def\@makefntext#1{\noindent\raggedright #1}%
\makeatother
\renewcommand\thefootnote{}%
\footnotetext{\fontsize{7.5}{9}\selectfont $^\ast$Corresponding to \textbf{Junyi Chen} (junyi.chen@sjtu.edu.cn), \textbf{Juntong Wu} (wujt@stu.pku.edu.cn), and \textbf{Weihang Chen} (chenjinzhi@xiaohongshu.com).}%
\addtocounter{footnote}{-1}%
\endgroup

\section{Introduction}
\label{sec:intro}

Recursive self-improvement (RSI) driven by coding agents (e.g., \texttt{Codex} and \texttt{AlphaEvolve} \citep{novikov2025alphaevolve}) promises to automate the labor-intensive iteration of post-training algorithms and their underlying ML systems. As frontier LLM development shifts toward post-training and reinforcement learning (RL), production engineering teams repeatedly face four recurring, high-stakes demands: (1)~accelerating distributed RL training pipelines such as GRPO/DAPO \citep{yu2025dapo,guo2025deepseekr1} and multi-turn tool-sandbox RL (\texttt{ReTool} \citep{feng2025retool}); (2)~onboarding and optimizing new dense, sparse, or looped-MoE architectures with exact numerical parity; (3)~supporting new policy-optimization objectives such as covariance-clipped RL (\texttt{Clip-Cov} \citep{cui2025clipcov}); and (4)~adapting post-training workflows to synthetic data generation and downstream tasks. Unlike homogeneous, stationary pre-training, modern post-training infrastructure---exemplified by our production stack \texttt{Relax} \citep{zhang2026relax}---tightly couples distributed training (Megatron-LM \citep{shoeybi2019megatron}), high-throughput rollout sampling (SGLang \citep{zheng2024sglang}, vLLM \citep{kwon2023vllm}), asynchronous resource orchestration (Ray \citep{moritz2018ray}), and online weight synchronization \citep{sheng2025hybridflow} within a single stateful, multi-module runtime.

\begin{figure}[t]
\centering
\includegraphics[width=\linewidth]{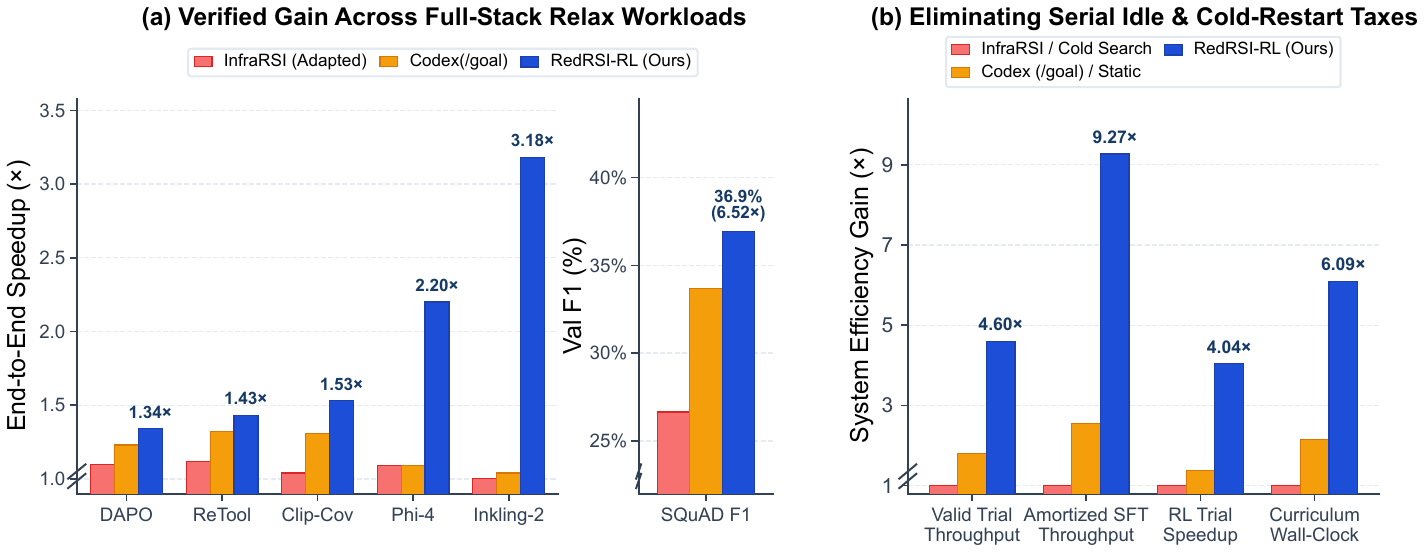}
\caption{\textbf{Overview of \method\ performance and system efficiency.} \textbf{(a)} Verified end-to-end speedups (up to $3.18\times$) and validation F1 gains ($6.52\times$) across four post-training RSI scenarios compared to \texttt{InfraRSI} and \texttt{Codex(/goal)}. \textbf{(b)} System efficiency gains from parallel agent overlap and in-engine \texttt{Relax} hot-tuning.}
\label{fig:teaser_overview}
\end{figure}

When deploying general-purpose agent loops or existing RSI workflows (e.g., \texttt{InfraRSI} \citep{infrarsi2025prior}) across our production multi-GPU post-training clusters, we repeatedly observed two coupled bottlenecks spanning agent orchestration and runtime execution:
\begin{itemize}[leftmargin=1.5em,itemsep=2.5pt,topsep=3pt]
  \item \textbf{Orchestration \& Search Barrier --- Static Workflows Fail Vertically Across Stages and Horizontally Across Parallel Agents:} Vertically, optimization bottlenecks shift across task regimes and even across phases of a single campaign (e.g., from initial numerical alignment to per-module kernel synthesis and late-stage cross-layer co-tuning); frozen pipelines (such as \texttt{InfraRSI}'s \texttt{B-Comp}) and monolithic verification gates cannot track these shifts, stalling on early failures or plateauing prematurely without persistent cross-training infrastructure and workflow memory. Horizontally, because the RL stack spans operators, loss functions, parallel training, and rollout engines, running a single sequential agent with an exclusive 8-GPU lock (e.g., \texttt{Codex} and \texttt{InfraRSI}) leaves GPUs idle during LLM reasoning bubbles, whereas dispatching uncoordinated parallel agents (e.g., \texttt{MetaGPT} \citep{hong2024metagpt}, \texttt{Parrot} \citep{lin2024parrot}, \texttt{Autellix} \citep{luo2025autellix}) leads to overlapping file edits, Git merge conflicts, and wasted multi-GPU evaluations on faulty patches.
  \item \textbf{Training Runtime Barrier --- Static Launch Bindings Impose Tuning Cold-Restart Taxes and Training-Time Drift:} Statically binding operator implementations and parallel topologies at process launch forces every candidate verification to cold-restart distributed \texttt{Ray + Megatron + SGLang} workers, reload checkpoints, and recapture CUDA Graphs---consuming $34.1\%$--$86.2\%$ ($448$--$1{,}307\,\text{s}$) of trial wall time and choking high-frequency multi-agent exploration. Meanwhile, during continuous curriculum SFT and long-horizon RL, sequence lengths (e.g., $3.6\text{K}{\rightarrow}14.5\text{K}$ and $1\text{K}{\rightarrow}4\text{K}$ tokens) and rollout tail distributions shift dynamically, causing static launch configurations to degrade in throughput or fail with out-of-memory (OOM) errors mid-run.
\end{itemize}

Guided by these production observations, we argue that effective post-training RSI requires \textbf{co-designing memory-driven, self-evolving agent workflows with an in-engine hot-tuning runtime}, rather than running stateless agent loops atop rigid, restart-heavy training engines. We introduce \textbf{\method} (\Cref{fig:teaser_overview,fig:arch_overview}), an end-to-end RSI framework natively co-designed with \texttt{Relax} \citep{zhang2026relax} around two synergistic pillars. First, on the orchestration side, \method\ introduces \textbf{memory-driven self-evolving multi-agent workflows} that represent orchestration as a declarative, online-mutable workflow graph backed by a persistent two-layer memory system (cross-training infrastructure memory and RSI orchestration/tuning memory). Vertically, the agent retrieves memory priors to autonomously plan and adapt task-specific optimization stages under guarded verification (pairing stage-selective agent checks with always-on user red-line invariants). Horizontally, \method\ dynamically restructures parallel specialist agents and tiered GPU sub-slices in response to stage transitions and closed-loop execution telemetry ($\mathbf{\Psi}_t$): collapsing to a serialized single-branch debugger during initial gate repair, partitioning into disjoint code scopes backed by asynchronous synthesis--verification overlap, tiered sub-GPU pre-screening, and conflict-free multi-branch merging during throughput exploration ($4.60\times$ higher valid trial rate with zero merge conflicts), and re-merging coupled scopes to break late-stage local optima.

Second, on the runtime side, \method\ introduces \textbf{in-engine \texttt{Relax} hot-tuning}---testing a candidate operator or configuration directly inside an already-running job to verify whether it improves throughput or lowers memory before deciding whether to keep it (applicable to both agent-proposed and human-selected candidates). Through multi-tier on-demand residency, \method\ avoids full-job cold restarts during RSI exploration: it hot-swaps synthesized Triton operators in seconds with sub-graph CUDA Graph recapture and switches Megatron/SGLang parallelism layouts via REST control APIs and multi-DP A/B rollout, eliminating $94.3\%$--$98.1\%$ of per-trial cold-restart overhead so runtime verification keeps pace with parallel agent generation. For RL rollout parameters and serving topology, the same mechanism supports true \emph{online hot-tuning} without interrupting live RL training; for complex actor kernel changes and SFT curricula, it accelerates throughput evaluation and multi-stage adaptation ($1.12\times$ vs.\ static and $1.55\times$ vs.\ cold search on 65-minute 3-stage SFT; $3.64\times$ vs.\ static and $9.27\times$ vs.\ cold search on 68-step amortized SFT; $6.09\times$ wall-clock speedup on a 320-step MoE curriculum). Evaluated under strictly matched LLM backbones and budgets across three 8-GPU Hopper clusters ($24$ GPUs total) and six benchmarks spanning four post-training scenarios, \method\ consistently outperforms domain-adapted \texttt{InfraRSI} and \texttt{Codex(/goal)}---notably reaching $1.34\times$ ($46.8\%$ \texttt{Train MFU}) on full-stack $8{\times}\text{H800}$ \texttt{DAPO}, $1.53\times$ on \texttt{Clip-Cov}, and $3.18\times$ higher throughput on full-stack \texttt{Inkling-2-Mini}; moreover, applying the same RSI loop to autonomous data synthesis and filtering inside the training cycle directly improves downstream model capability, lifting \texttt{Qwen3-0.6B} closed-book QA accuracy to $36.92\%$ Val F1 ($6.52\times$).

\paragraph{Contributions.}
To the best of our knowledge, \method\ is the \textbf{first system to bring recursive self-improvement (RSI) to post-training and RL infrastructure}. In summary, we make the following contributions:
\begin{enumerate}[leftmargin=1.5em,itemsep=2pt,topsep=3pt]
  \item \textbf{Production Diagnosis of Post-Training RSI Bottlenecks (\Cref{sec:motivation}):} Through controlled diagnostic studies across $8{\times}\text{H800}$, $8{\times}\text{H20-141G}$, and $8{\times}\text{H20-96G}$ clusters, we quantify why static workflows fail vertically across shifting task stages and horizontally under serial GPU starvation or unpartitioned multi-agent contention, and how cold-restart taxes and dynamic sequence drift bottleneck post-training runtimes.
  \item \textbf{Memory-Driven Self-Evolving Multi-Agent Workflows (\Cref{sec:design_workflow,sec:design_scheduler}):} We design a declarative, self-evolving workflow backed by persistent cross-run infrastructure and RSI orchestration memory that autonomously plans task stages under guarded verification and dynamically allocates conflict-free parallel specialist agents over tiered GPU sub-slices with asynchronous overlap and closed-loop telemetry feedback ($\mathbf{\Psi}_t \rightarrow W_{t+1}$).
  \item \textbf{In-Engine \texttt{Relax} Hot-Tuning (\Cref{sec:design_autotune}):} We introduce a REST-driven hot-tuning control plane with multi-tier state residency, sub-graph CUDA Graph recapture, multi-DP A/B rollout testing, dynamic TP/CP/EP switching, and bounded rollback---avoiding full-job restarts during RSI search while supporting online RL rollout co-adaptation and multi-stage curriculum tuning.
  \item \textbf{Comprehensive Evaluation Across Four Post-Training Scenarios (\Cref{sec:eval}):} Across 40 accelerators on four clusters ($24$ Hopper GPUs and a $16$-NPU Huawei Ascend~910C multi-node cluster), we validate \method\ on training acceleration (\texttt{DAPO-Prod}, \texttt{ReTool}), new model support (\texttt{Inkling-2-Mini}, \texttt{Phi-4-mini}, \texttt{Qwen4-35B-A3B}), new RL algorithm support (\texttt{Clip-Cov}), scenario adaptation (\texttt{SQuAD}), and live non-stationary \texttt{Relax} curricula through rigorous end-to-end and ablation studies.
\end{enumerate}

\FloatBarrier
\section{Background and Motivation}
\label{sec:motivation}

\subsection{RSI and Post-Training RL Infrastructure}
\label{sec:bg_rl_rsi}

\begin{figure}[t]
\centering
\includegraphics[width=\linewidth]{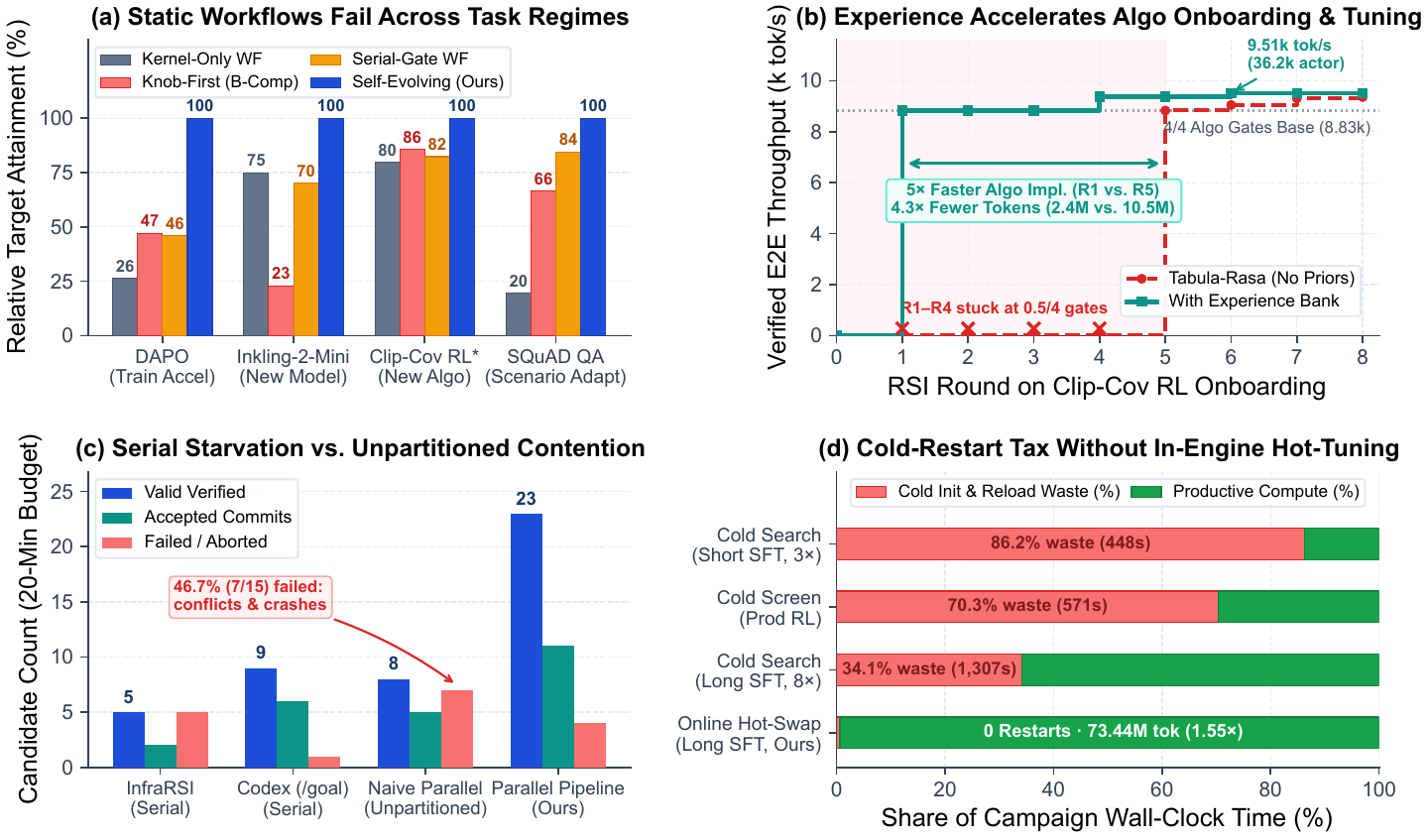}
\caption{\textbf{Empirical motivation for workflow--runtime co-design.} \textbf{(a)} Static workflows stall across diverse post-training regimes ($^*$post-gate; cold-start onboarding passes $0/4$ gates without repair). \textbf{(b)} Cross-round experience accelerates algorithm onboarding by $5\times$. \textbf{(c)} Serial locks limit exploration while naive parallelism suffers high abort rates. \textbf{(d)} Cold engine restarts consume $34.1\%$--$86.2\%$ of trial wall time, whereas in-engine hot-tuning avoids full-job restarts.}
\label{fig:motivation_insights}
\end{figure}

Recursive self-improvement (RSI) provides a general paradigm for automating continuous engineering iteration across ML algorithms and infrastructure. Any optimization task can be onboarded into RSI as long as it satisfies three core properties---\textbf{Loop}, \textbf{Eval}, and \textbf{Metric}:
(1)~\textbf{Loop (Closed-Loop Iteration)} exposes an explicit mutable surface (code, configuration, algorithm, or data policy) coupled with a repeatable execution loop;
(2)~\textbf{Eval (Automated Verification)} provides external, reproducible quality gates that objectively adjudicate whether each candidate modification is valid and safe; and
(3)~\textbf{Metric (Quantifiable Objective)} defines a clear numerical target---such as speedup, MFU, pass rate, or cost efficiency---that directly drives candidate selection and pruning.
Starting from a seed codebase $\theta_0$, coding agents iteratively diagnose bottlenecks, propose patches, validate them on real hardware, and promote verified gains.

Modern post-training RL infrastructure (e.g., \texttt{Relax} \citep{zhang2026relax}, \texttt{veRL} \citep{sheng2025hybridflow}) executes a tightly coupled, multi-stage pipeline within every optimization step: (i)~autoregressive rollout sampling on inference engines (e.g., SGLang \citep{zheng2024sglang} and vLLM \citep{kwon2023vllm}) with long-tailed response lengths and optional multi-turn tool sandboxes; (ii)~policy/reference log-probability evaluation and custom advantage/loss computation (e.g., GRPO, DAPO, Clip-Cov); (iii)~3D-parallel actor parameter updates (Megatron-LM \citep{shoeybi2019megatron}); and (iv)~online weight synchronization back to rollout workers, all orchestrated over shared GPUs via Ray \citep{moritz2018ray}. End-to-end throughput and stability therefore depend jointly on operator kernels, cross-engine resource placement, HBM headroom, and dynamic batching/packing policies---and shift continually across new architectures, RL objectives, and non-stationary sequence curricula. While recent systems demonstrate RSI on isolated kernels or stationary training workflows (\texttt{InfraRSI} \citep{infrarsi2025prior}), deploying RSI across our production \texttt{Relax} post-training workloads surfaced recurring orchestration and runtime bottlenecks that directly motivated \method's design (\Cref{fig:motivation_insights}).

\subsection{Orchestration and Execution Bottlenecks}
\label{sec:motiv_orch}

\paragraph{Vertical Rigidity Across Stages \& \emph{Tabula-Rasa} Waste.}
In our production post-training workflows, engineers continually switch between onboarding new architectures, integrating new RL objectives, and squeezing throughput out of mature pipelines---naturally reusing prior debugging knowledge and adapting their tactics as bottlenecks shift. When we ran static RSI pipelines on the same workloads, however, \textbf{no single static workflow generalized, and resetting without prior memory wasted costly multi-GPU trials} (\Cref{fig:motivation_insights}a,b). Across four representative post-training regimes, a static \texttt{Kernel-Only} workflow reaches $74.9\%$ relative attainment on a 26.4B sparse MoE actor yet drops to $26.3\%$ on \texttt{DAPO} RL (leaving rollout serving untuned) and $19.5\%$ on data-centric QA. Conversely, a static \texttt{Knob-First} workflow reaches $66.5\%$ on data-centric QA yet hits OOM ($22.8\%$ attainment) on sparse MoE when scaling batch size before chunking vocabulary logits. On from-scratch RL algorithm onboarding, it passes $0/4$ onboarding gates (failing all four) and plateaus at $85.6\%$ even post-gate because CUDA Graph capture crashes until host-synchronizing scalar readbacks are removed. A \texttt{Serial-Gate} workflow clears onboarding safely ($82.3\%$--$84.5\%$) but throttles parallel cross-layer discovery ($45.9\%$--$70.0\%$). Furthermore, starting every new task \emph{tabula rasa} forces agents to rediscover basic onboarding invariants: on from-scratch covariance-clipped RL onboarding (\Cref{fig:motivation_insights}b), a zero-prior run stalls at $0.5/4$ failing gates across Rounds~1--4 and only passes in Round~5 ($10.48\text{M}$ tokens), whereas persisting cross-round memory clears all $4/4$ gates in \textbf{Round~1 ($5.0\times$ fewer rounds, $4.3\times$ fewer tokens)} and reaches $9.51\text{k tok/s}$ by Round~6.

\paragraph{Horizontal Trade-Off: Serial GPU Starvation vs.\ Uncoordinated Parallel Contention.}
A second practical pattern emerged on 8-GPU nodes: \textbf{serial agent locks starved GPUs during LLM reasoning, whereas naively launching parallel agents caused severe edit contention} (\Cref{fig:motivation_insights}c). Single-agent sequential loops (\texttt{InfraRSI}, \texttt{Codex}) hold whole-node 8-GPU locks across $35$--$100\,\text{s}$ LLM reasoning turns, leaving accelerators idle (up to $88.9\%$ during initial profiling) and verifying only $5$--$9$ candidates in $20\,\text{min}$. Yet simply launching multiple agents concurrently without scope partitioning or fast pre-filtering causes sibling agents to edit overlapping files ($25.0\%$ merge conflicts) and wastes GPU leases on broken patches, yielding a $46.7\%$ ($7/15$) failure rate and only $8$ valid candidates---nearly $3\times$ fewer than our closed-loop parallel pipeline ($23$ valid, $11$ merged). Achieving high exploration throughput therefore requires overlapping agent reasoning with GPU execution, isolating parallel code scopes, and feeding execution telemetry (conflicts, failures, and wait bubbles) back to restructure subsequent rounds.

\subsection{Runtime Bottlenecks}
\label{sec:motiv_runtime}

\paragraph{Cold-Restart Tax During Iterative RSI Search.}
On production \texttt{Relax} jobs, even well-orchestrated agents ran into a severe engine startup wall: statically binding operators and parallel topologies at process launch forced every kernel or parallelism trial to tear down and relaunch distributed Ray workers, NCCL process groups, Megatron checkpoints, and SGLang CUDA Graphs (\Cref{fig:motivation_insights}d). Across real 8-GPU campaigns, these cold restarts consume \textbf{$86.2\%$ ($448\,\text{s}$)} of wall time in 3-restart short SFT tuning, \textbf{$70.3\%$ ($571\,\text{s}$)} per production RL screening trial, and \textbf{$34.1\%$ ($1{,}307\,\text{s}$)} across an 8-restart 65-minute SFT curriculum search---severely bottlenecking how many candidates parallel agents can evaluate per hour.

\paragraph{Non-Stationary Workload Drift During Continuous Training.}
Beyond iterative search, static launch configurations also degrade performance \emph{within a single long-horizon training run}. In post-training curricula, input sequence lengths grow dramatically across stages ($3.6\text{K}{\rightarrow}14.5\text{K}$ tokens in multi-stage SFT; $1\text{K}{\rightarrow}4\text{K}$ in sparse MoE), while RL rollout response lengths and tail latencies shift continually as the policy improves \citep{hu2026smartthinker}. These runtime shifts alter HBM pressure, optimal kernel tiling, sequence packing efficiency, and rollout tensor-parallel balance mid-run, causing static launch configurations to underutilize hardware or run out of memory (OOM). Overcoming both runtime walls requires in-engine hot-tuning hooks that preserve GPU allocations and resident state on demand, avoiding full-job cold restarts during search and enabling live adaptation (\Cref{fig:motivation_insights}d: $0$ full-job restarts, $1.12\times$ vs.\ static and $1.55\times$ vs.\ cold search).

\section{\texorpdfstring{\method}{RedRSI-RL} Design}
\label{sec:design}

\begin{table}[!htbp]
\centering
\caption{\textbf{Comparison of \method\ against existing post-training optimization paradigms.} Symbols denote full support (\cmark), partial support (\pmark), and lack of support (\xmark).}
\label{tab:paradigm_compare}
{\footnotesize
\setlength{\tabcolsep}{4.2pt}
\begin{tabular}{lcccccc}
\toprule
\textbf{System Capability} & \textbf{Manual} & \textbf{Kernel RSI} & \textbf{Codex} & \textbf{InfraRSI} & \textbf{RSIPod} & \textbf{\method} \\
\midrule
Optimization Scope & Full-Stack & Single-Op & Full-Stack & Full-Stack & Full-Stack & \textbf{Full-Stack} \\
Persistent Cross-Run \& RSI Memory System & \cmark & \xmark & \xmark & \pmark & \xmark & \cmark \\
From-Scratch Onboarding + Kernels + Config & \cmark & \xmark & \cmark & \xmark & \pmark & \cmark \\
Memory-Driven Workflow \& Stage Self-Evolution & \xmark & \xmark & \xmark & \xmark & \xmark & \cmark \\
Parallel Disjoint-Scope Agents \& Conflict-Free Merge & \xmark & \xmark & \xmark & \xmark & \pmark & \cmark \\
Closed-Loop Telemetry Feedback ($\mathbf{\Psi}_t \rightarrow W_{t+1}$) & \xmark & \xmark & \xmark & \xmark & \xmark & \cmark \\
In-Engine Multi-Tier Hot-Tuning (Training \& Rollout) & \xmark & \xmark & \xmark & \xmark & \pmark & \cmark \\
\bottomrule
\end{tabular}}
\end{table}

\begin{figure}[t]
\centering
\includegraphics[width=0.95\linewidth]{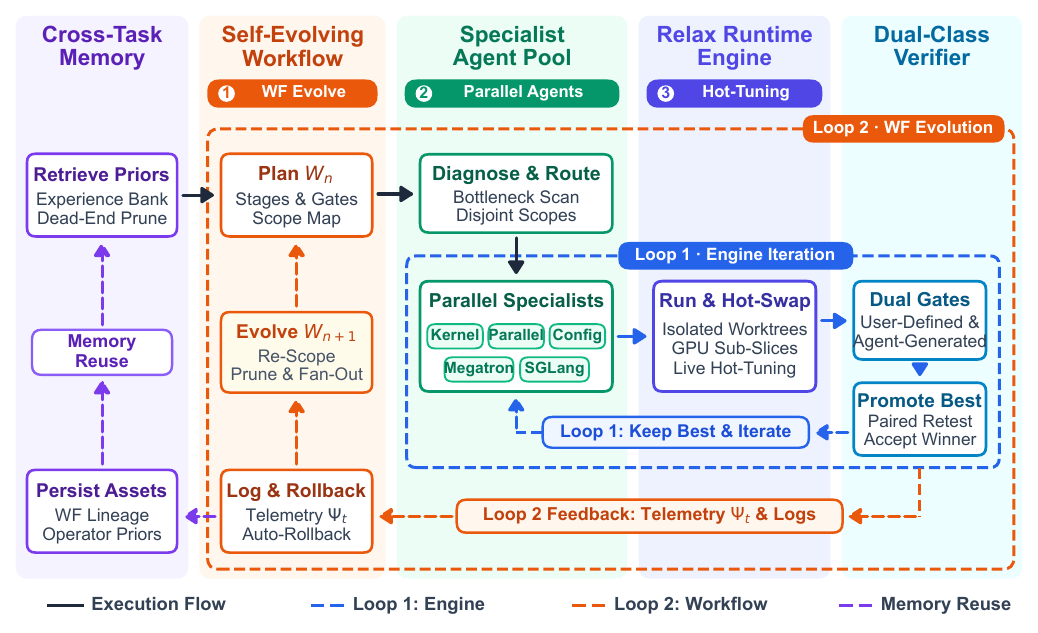}
\caption{\textbf{End-to-end architecture of \method.} Two nested closed loops unify \textbf{(1)~Memory-Driven Workflow Self-Evolution}, \textbf{(2)~Parallel Agent Execution \& Overlap}, and \textbf{(3)~In-Engine \texttt{Relax} Hot-Tuning}.}
\label{fig:arch_overview}
\end{figure}

To overcome the orchestration and runtime barriers diagnosed in \Cref{sec:motivation} (\Cref{tab:paradigm_compare}), \method\ operationalizes the \emph{Loop--Eval--Metric} paradigm through an algorithm--system co-design (\Cref{fig:arch_overview}). Given a mutable post-training stack $\theta$ and a user-specified task objective $\mathcal{M}(\theta)$---whether step latency / training-stage utilization (\texttt{Train MFU}), steady-state token throughput ($\text{e2e tok/s}$), or held-out model quality (e.g., validation F1)---\method\ solves the constrained optimization problem
\begin{equation}
  \max_{\theta}\; \mathcal{M}(\theta)
  \qquad \text{s.t.}\;\; V_{\text{hard}}(\theta) = 1,\;\; V_{\text{goal}}^{(s)}(\theta) = 1,
\label{eq:rsi_obj}
\end{equation}
where $V_{\text{hard}}$ enforces unconditional production invariants (correctness, numerical/gradient parity, and memory safety) and $V_{\text{goal}}^{(s)}$ activates stage-appropriate verification criteria for the current optimization stage $s$.

As illustrated in \Cref{fig:arch_overview}, \method\ couples two nested closed loops across three co-designed layers: an outer \textbf{Memory-Driven Self-Evolving Multi-Agent Workflow} (\Cref{sec:design_workflow}) that leverages a persistent cross-run memory system to autonomously adapt optimization stages, parallel agent scopes, and workflow topologies; a \textbf{Parallel Agent Execution \& Overlap} layer (\Cref{sec:design_scheduler}) that hides LLM reasoning latency behind GPU evaluation while preventing edit collisions; and an \textbf{In-Engine \texttt{Relax} Hot-Tuning} layer (\Cref{sec:design_autotune}) that tests candidate operators and configurations directly inside running jobs via multi-tier on-demand residency, avoiding full-job restarts during search and enabling online RL rollout co-adaptation.

\subsection{Memory-Driven Self-Evolving Multi-Agent Workflow}
\label{sec:design_workflow}

\begin{figure}[t]
\centering
\includegraphics[width=\linewidth]{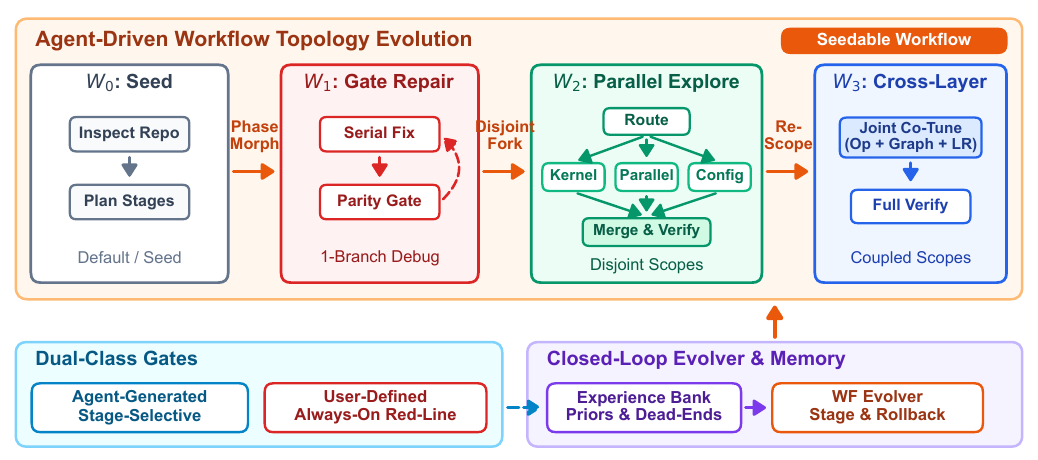}
\caption{\textbf{Memory-driven workflow self-evolution.} \method\ retrieves persistent cross-run memory to plan stages, evolve parallel scopes ($W_0 \rightarrow W_3$) from telemetry $\mathbf{\Psi}_t$, and enforce guarded verification.}
\label{fig:workflow_evolve}
\end{figure}

Post-training optimization is inherently non-stationary: a from-scratch model or RL algorithm onboarding task must first resolve broken numerical parity before any throughput search is meaningful, whereas a runnable production pipeline benefits immediately from parallel kernel and parallelism exploration---and later stalls unless coupled modules are co-optimized. Hard-coding a static multi-agent pipeline or restarting every campaign \emph{tabula rasa} inevitably mismatches at least one of these regimes. \method\ instead represents orchestration as a declarative, online-mutable workflow $W_t$ (\Cref{fig:workflow_evolve}) driven by a persistent memory system that accumulates both domain and orchestration experience across runs.

\paragraph{Persistent Cross-Run \& RSI Orchestration Memory.}
Rather than treating each optimization campaign as an isolated search, \method\ integrates directly with an \textbf{internal persistent memory center} already deployed in our production workflow to consolidate verified engineering lessons across both human-led and agent-driven runs. The memory system spans two complementary layers:
\begin{enumerate}[leftmargin=1.5em,itemsep=2pt,topsep=2pt]
  \item \textbf{Cross-Training Infrastructure Memory (Production Memory Center):} Organizes verified best-known configurations, model-onboarding fixes, numerical-parity failure signatures, and kernel recipes indexed by model architecture, GPU type, and sequence-length regime. Before tuning a new workload, both engineers and \method\ agents query matched historical entries to warm-start launch configurations, obtain parameter diffs, and establish expected MFU/throughput targets; after a run completes, new results are automatically compared against the matched-scenario baseline over the same measurement window, and strictly superior verified configurations are submitted as revisions to update the canonical entry.
  \item \textbf{RSI Orchestration \& Tuning Memory:} Maintained internally by the RSI framework across campaigns, recording effective workflow topologies, stage-transition lineages, parallel scope decompositions, runtime tuning lessons, and negative dead-end patterns.
\end{enumerate}
At campaign launch and round boundaries, \method\ retrieves priors from both layers to warm-start stage planning, guide specialist synthesis, and prune previously failed directions before spending multi-GPU compute---closing a continuous flywheel in which production runs accelerate RSI and verified RSI discoveries enrich the shared team memory.

\paragraph{Autonomous Stage Planning \& Guarded Verification.}
Each campaign initializes an isolated workflow copy $W_0$ from either a built-in default or a user-provided seed specification, leaving user templates untouched. Grounded in retrieved memory priors, repository layout, baseline diagnostics, and the target objective $\mathcal{M}(\theta)$, the planning agent synthesizes a task-specific sequence of optimization stages with tailored exit criteria. At every round boundary, an online stage controller evaluates gate progress, marginal metric gains, and reasoning cost to decide whether to stay in the current stage, freeze a newly verified baseline and advance, or replan remaining stages when bottlenecks shift. To keep verification both fast and uncheatable, \method\ pairs lightweight, \emph{agent-generated} stage-selective checks (activated progressively as optimization matures) with \emph{user-defined} red-line gates that remain always-on across every stage to enforce correctness, numerical parity, and memory safety.

\paragraph{Memory- \& Telemetry-Guided Workflow Evolution.}
At round boundaries, the workflow evolver fuses persistent memory priors with gate diagnostics and closed-loop execution telemetry $\mathbf{\Psi}_t$ (\Cref{sec:design_scheduler}) to adapt $W_t \rightarrow W_{t+1}$ along both the longitudinal and horizontal axes. When early onboarding or parity checks fail, the evolver contracts the workflow into a focused single-branch repair loop to eliminate duplicate traceback overhead; once baseline correctness holds, it fans out specialist agents across mutually disjoint code scopes (e.g., Triton kernels, distributed parallelism, configuration, training engine, and rollout serving) for conflict-free parallel exploration. As isolated per-module gains saturate, the evolver re-merges coupled scopes---such as positional encoding with CUDA Graph capture, or data synthesis with training recipes---to escape local optima, while pruning redundant repository-discovery steps once codebase structure is established. Every proposed workflow update is checked for structural validity and mandatory post-merge verification before activation; if a mutated workflow regresses in empirical yield or gate pass rate, \method\ automatically reverts to the highest-yield prior topology $W^*$.

\subsection{Parallel Agent Execution \& Overlap}
\label{sec:design_scheduler}

\begin{figure}[t]
\centering
\includegraphics[width=\linewidth]{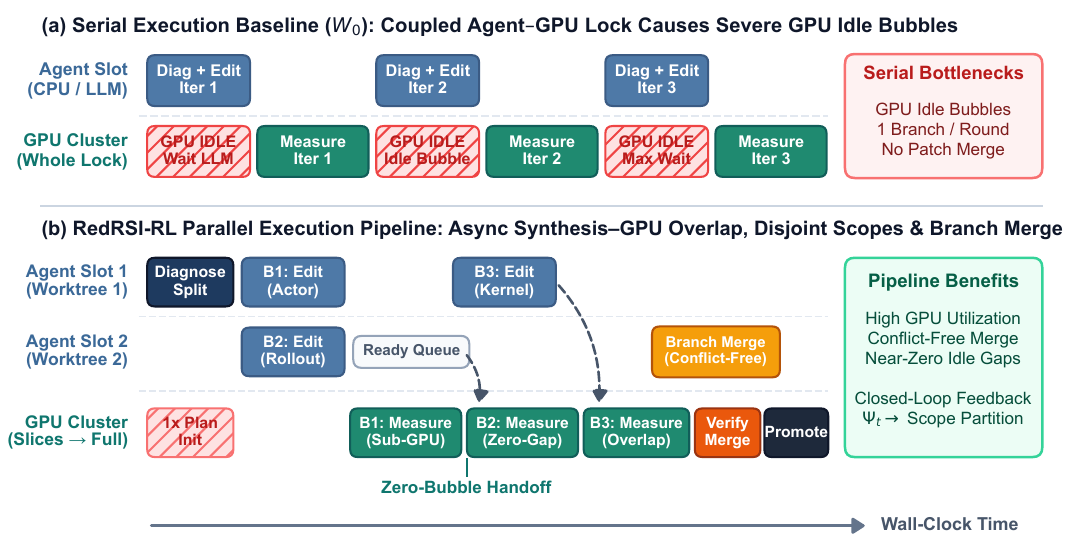}
\caption{\textbf{Serial execution vs.\ \method\ parallel agent execution and overlap.} \textbf{(a)} Serial agents leave GPUs idle during LLM reasoning. \textbf{(b)} \method\ overlaps asynchronous synthesis with tiered GPU evaluations and conflict-free branch merging.}
\label{fig:dag_scheduler}
\end{figure}

While \Cref{sec:design_workflow} decides \emph{how} agents should be specialized and staged, realizing that parallelism on multi-GPU hardware without idle bubbles or merge collisions requires decoupling agent thinking from GPU execution (\Cref{fig:dag_scheduler}).

\paragraph{Overlapping Agent Synthesis with GPU Verification.}
In serial RSI loops (\Cref{fig:dag_scheduler}a), holding a whole-cluster GPU lock while an LLM inspects logs and synthesizes patches exposes agent latency directly as GPU idle time. \method\ hides this orchestration overhead through three concrete execution mechanisms (\Cref{fig:dag_scheduler}b):
\begin{itemize}[leftmargin=1.5em,itemsep=2pt,topsep=2pt]
  \item \textbf{Producer--Consumer Async Overlap:} Parallel specialist agents---each bound to a disjoint module scope (e.g., Triton kernels, parallelism configuration, actor engine, or rollout serving) inside its own isolated Git worktree---continuously generate, statically preflight, and enqueue ready patches while the GPU executor drains active runs, shrinking inter-trial handoff gaps to $\sim 1$--$2\,\text{s}$.
  \item \textbf{Two-Tier Sub-GPU Screening \& Early Preemption:} Localized kernel and rollout probes execute concurrently on topology-aligned NVLink GPU sub-slices under hermetic device, port, and cache isolation, aborting NaN, parity-drifting, or regressive candidates at step~1 while reserving full-node barriers exclusively for final paired acceptance.
  \item \textbf{Conflict-Free Multi-Branch Composition:} Before full-node verification, the merger inspects file- and hunk-level overlaps across all probe-passing branches, composes the highest-yield set of mutually orthogonal patches into a single combined verification run, and retains conflicting runners-up as fallbacks if the merged branch fails parity.
\end{itemize}

\paragraph{Closed-Loop Telemetry Feedback ($\mathbf{\Psi}_t \rightarrow W_{t+1}$).}
At the end of round $t$, the execution layer summarizes scheduling behavior into a compact telemetry vector $\mathbf{\Psi}_t$ capturing full-node wait time, CPU-to-GPU handoff bubbles, pairwise edit-conflict rate, early-abort rate, and GPU occupancy. Feeding $\mathbf{\Psi}_t$ directly back into the workflow evolver (\Cref{sec:design_workflow}) closes the loop: observed edit collisions trigger finer disjoint scope partitioning in $W_{t+1}$, high abort rates insert lightweight pre-filters upstream of multi-GPU probes, elevated handoff gaps prune redundant planning steps, and under-utilized GPU slices widen parallel specialist fan-out.

\subsection{In-Engine \texttt{Relax} Hot-Tuning}
\label{sec:design_autotune}

\begin{figure}[t]
\centering
\includegraphics[width=\linewidth]{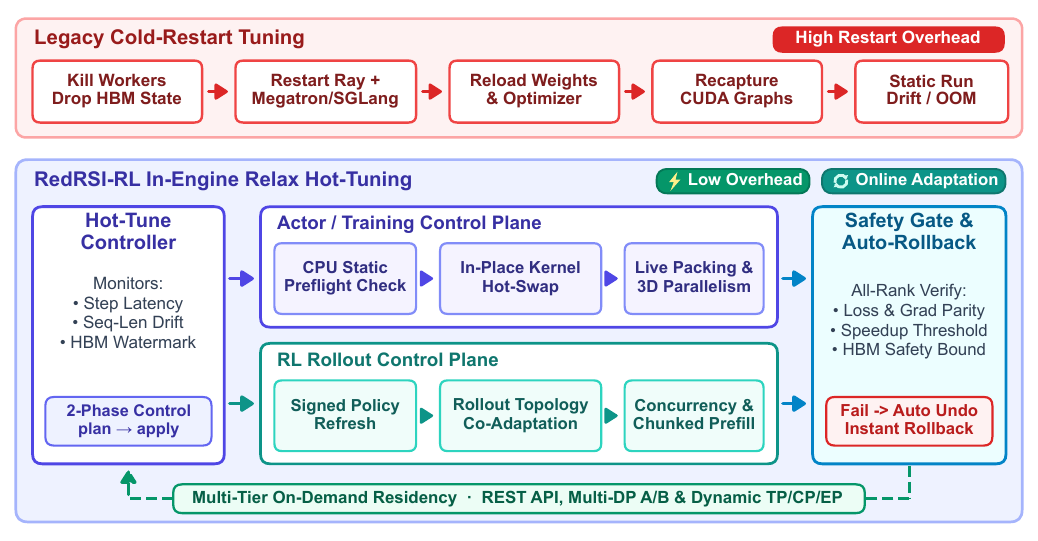}
\caption{\textbf{Legacy cold-restart tuning vs.\ \method\ in-engine \texttt{Relax} hot-tuning.} Multi-tier state residency and REST control APIs avoid full-job restarts during search and enable online RL rollout co-adaptation.}
\label{fig:relax_autotune}
\end{figure}

Static launch bindings in distributed post-training engines impose a dual runtime penalty: during RSI exploration, cold-restarting \texttt{Ray + Megatron + SGLang} on every candidate wastes $34.1\%$--$86.2\%$ of trial wall time on job scheduling, process initialization, weight reloading, and full CUDA Graph recapture; and during continuous runs, locked configurations degrade in throughput or hit out-of-memory (OOM) failures as sequence lengths and RL response tails shift mid-run. \method\ addresses \emph{both} bottlenecks through \textbf{in-engine \texttt{Relax} hot-tuning} (\Cref{fig:relax_autotune})---testing a new operator or configuration directly inside an already-running job to verify whether it runs faster or uses less memory before deciding whether to keep it, regardless of whether the candidate is proposed by an agent or selected by an engineer.

\paragraph{Production Control Plane Capabilities.}
To eliminate the cold-restart and drift bottlenecks exposed by RSI, we natively integrate a revision-checked, idempotent hot-tuning control plane (\emph{plan} $\rightarrow$ \emph{apply} $\rightarrow$ \emph{verify} $\rightarrow$ \emph{rollback}) directly into our production RL framework \texttt{Relax} \citep{zhang2026relax} (with automatic fallback to isolated process-level verification for standalone repositories). Extending weight-resident code-reload sandboxes \citep{wu2026rsinfer,haoailab2026rsipod}, this in-engine layer provides five practical capabilities:
(1)~\textbf{complete REST control APIs} for on-demand profiling, hot-tuning, progressive rollout, and rollback;
(2)~\textbf{multi-DP A/B testing and gradual rollout} across RL rollout pools, isolating candidate serving changes on a subset of data-parallel replicas before cluster-wide promotion;
(3)~\textbf{fast dynamic TP/CP/EP parallelism switching} across both training and inference engines;
(4)~\textbf{partial-rollout failure recovery}, which cleanly reverts the inference pool if a progressive rollout fails mid-way; and
(5)~\textbf{multi-tier on-demand state residency} tailored to the exact scope of each mutation.

\paragraph{Multi-Tier On-Demand Residency (Precise Restart Accounting).}
Rather than treating all live updates as uniformly ``zero-restart'' or assuming optimizer states remain strictly resident in HBM across every mutation, \texttt{Relax} hot-tuning preserves exactly the state compatible with each change while keeping the job allocation and GPUs intact ($0$ full-job restarts):
\begin{itemize}[leftmargin=1.5em,itemsep=2pt,topsep=2pt]
  \item \textbf{Tier 1 --- Rollout Concurrency \& Policy Refresh:} Adjusting inference concurrency limits or chunked-prefill policies reuses existing SGLang workers, weights, and captured CUDA Graphs without worker rebuilds.
  \item \textbf{Tier 2 --- Fixed-Topology Operator Hot-Swap:} Swapping a training operator (e.g., fused cross-entropy or SwiGLU backward) after CPU static preflight keeps training worker processes, model weights, and optimizer states resident. When CUDA Graphs are enabled, \texttt{Relax} warms up the new operator and captures only its forward/backward sub-graph without recapturing the entire network.
  \item \textbf{Tier 3 --- Parallelism Layout Switching (TP/CP/EP):} Reconfiguring training parallelism reuses existing workers when possible or activates/rebuilds target worker groups when the new layout is absent (note that some CPU-offload paths clear idle-layout Adam history), while retaining the job and allocated GPUs and keeping or transferring only the weight shards needed by each rank. On the serving plane, \texttt{SGLang} \texttt{TP1}$\leftrightarrow$\texttt{TP2} switches drain in-flight requests, rebuild replicas in batches, resynchronize weights, and resume traffic without restarting the RL job.
\end{itemize}

\paragraph{Scoped Online vs.\ Throughput-Only Hot-Tuning \& Exact Rollback Boundaries.}
We explicitly distinguish two operating modes to balance correctness and engineering complexity. For \textbf{RL rollout parameters and rollout parallelism}, \texttt{Relax} performs true \textbf{online hot-tuning}---applying A/B-tested updates to live rollout pools without interrupting production RL training or compromising algorithmic correctness. By contrast, for \textbf{complex actor mutations} (such as Megatron fused kernels) or \textbf{SFT parallelism layout tuning}, \method\ runs \textbf{throughput-oriented hot-tuning} (not claiming online algorithmic continuation across layout changes): candidate layouts are benchmarked for MFU and throughput from identical initial weights over matched workloads without carrying training state across trials. Every live update is guarded by all-rank safety checks (loss parity, gradient-norm bounds, throughput gain, and memory ceilings) with well-defined rollback boundaries: for replayable training steps, if a violation is caught \emph{before} the optimizer update, \texttt{Relax} restores the previous operator and RNG state and recomputes gradients on the same batch; if a new operator has already committed multiple optimizer steps, reverting to the prior operator does \emph{not} retroactively unwind model weights, master weights, Adam first/second moments, or step counters (and any discarded accumulated gradients must be recomputed).

\FloatBarrier
\section{Evaluation}
\label{sec:eval}

We evaluate \method\ through controlled experiments across three 8-GPU Hopper clusters ($24$ GPUs total, plus a $16{\times}\text{Ascend~910C}$ NPU cluster for end-to-end trace validation) organized around four core questions matching our algorithm--system co-design:
\begin{enumerate}[leftmargin=1.5em,itemsep=1.5pt,topsep=2pt]
  \item \textbf{End-to-End Main Results (\Cref{sec:eval_main}):} How much end-to-end speedup, training-stage MFU (\texttt{Train MFU}), and time-to-target (TTT) acceleration does \method\ achieve over \texttt{InfraRSI} \citep{infrarsi2025prior} and \texttt{Codex(/goal)} under strictly matched seed commits, evaluators, and budgets?
  \item \textbf{Workflow Self-Evolution (\Cref{sec:eval_algo}):} How do online workflow mutations ($W_0 \rightarrow W_1 \rightarrow W_2 \rightarrow W_3$) unlock multi-stage cross-stack optimization chains compared to static-workflow ablations (\textbf{\method\ w/o WF Evolve}) and baselines?
  \item \textbf{Parallel Agent Execution \& Overlap (\Cref{sec:eval_sys}):} How effectively do asynchronous synthesis--verification overlap, tiered sub-GPU pre-screening, conflict-free merging, and closed-loop $\mathbf{\Psi}_t \rightarrow W_{t+1}$ feedback eliminate serial idle bubbles and multi-agent merge collisions?
  \item \textbf{In-Engine Hot-Tuning (\Cref{sec:eval_autotune}):} How much per-trial restart overhead does multi-tier \texttt{Relax} hot-tuning eliminate inside a running job, and how effectively does it accelerate RL rollout co-adaptation and multi-stage SFT/MoE curricula?
\end{enumerate}

\subsection{Experiment Setup}
\label{sec:eval_setup}

\paragraph{Implementation.}
We implement \method\ as a modular Python framework integrated with \texttt{Relax} \citep{zhang2026relax}. Each RSI campaign executes in an isolated per-run workspace containing its evolved workflow specification (seeded from either a default or user-provided template), verification gate runner, execution traces, and self-contained optimization deliverables (summary report, verified Git patch, and reproduction script), supporting context-preserving pause, resume, and human-in-the-loop steering.

\begin{table}[!htbp]
\centering
\caption{\textbf{Summary of heterogeneous evaluation clusters across NVIDIA Hopper GPUs and Huawei Ascend NPUs.}}
\label{tab:clusters}
{\footnotesize
\setlength{\tabcolsep}{3.0pt}
\begin{tabular*}{\linewidth}{@{\extracolsep{\fill}}llllll}
\toprule
\textbf{Cluster} & \textbf{Accelerator} & \textbf{Peak BF16} & \textbf{Memory \& BW} & \textbf{Interconnect} & \textbf{Runtime Stack} \\
\midrule
C1: Hopper-H800 & $8{\times}$ H800 & 989.5 TF/GPU & 80 GB (3.35 TB/s) & NVSwitch & \texttt{Relax} (Megatron + SGLang) \\
C2: Hopper-H20-141G & $8{\times}$ H20-141G & 148.0 TF/GPU & 141 GB (4.8 TB/s) & 900 GB/s NVLink & \texttt{Relax} (Megatron + SGLang) \\
C3: Hopper-H20-96G & $8{\times}$ H20-96G & 148.0 TF/GPU & 96 GB (4.0 TB/s) & 900 GB/s NVLink & \texttt{Relax} (Megatron + SGLang) \\
C4: Ascend-910C & $16{\times}$ Ascend 910C & NPU BF16 & 128 GB HBM/NPU & HCCS / RoCE & \texttt{Relax} (Megatron + HCCL) \\
\bottomrule
\end{tabular*}}
\end{table}

\begin{table}[!htbp]
\centering
\caption{\textbf{Taxonomy of evaluated post-training workloads across four RSI scenarios.} All five RL workloads run full-stack 8-GPU \texttt{Relax} loops at matched global batch sizes; \texttt{SQuAD} QA evaluates synthetic data curation (Val F1).}
\label{tab:task_taxonomy}
{\footnotesize
\setlength{\tabcolsep}{4.0pt}
\renewcommand{\arraystretch}{1.22}
\begin{tabular}{>{\centering\arraybackslash}m{2.05cm}>{\raggedright\arraybackslash}m{2.10cm}>{\centering\arraybackslash}m{1.70cm}>{\raggedright\arraybackslash}m{4.25cm}>{\raggedright\arraybackslash}m{4.75cm}}
\toprule
\rowcolor{catband}
\textbf{\color{reportnavy}Scenario} & \textbf{\color{reportnavy}Workload} & \textbf{\color{reportnavy}Cluster} & \textbf{\color{reportnavy}Task Overview} & \textbf{\color{reportnavy}Mutable Scope \& Verification} \\
\midrule
\rowcolor{scenblue}
 & \textbf{\texttt{DAPO}} & \textcolor{tealc}{\textbf{$8{\times}\text{H800}$}} & Accelerate full-stack production DAPO-Math RL training & \textcolor{reportnavy}{\textbf{Edit:}} 3D Megatron, SGLang rollout, Triton ops. \textcolor{tealc}{\textbf{Verify:}} RL parity; s/step, \texttt{Train MFU}. \\
\rowcolor{scenblue}
\multirow{-4}{*}{\renewcommand{\arraystretch}{0.95}\begin{tabular}{@{}c@{}}\textbf{\color{reportnavy}Training}\\\textbf{\color{reportnavy}Acceleration}\end{tabular}} & \textbf{\texttt{ReTool}} & \textcolor{tealc}{\textbf{$8{\times}\text{H800}$}} & Accelerate multi-turn code-sandbox agentic RL rollout \& training & \textcolor{reportnavy}{\textbf{Edit:}} Resident SGLang TP/LPM, async sandbox, recompute/ops. \textcolor{tealc}{\textbf{Verify:}} RL parity; s/step, \texttt{Train MFU}. \\
\midrule
\rowcolor{scenteal}
 & \textbf{\texttt{Inkling-2-Mini}} & \textcolor{tealc}{\textbf{$8{\times}\text{H20-96G}$}} & Onboard \& optimize 26.4B Looped-MoE ($8\text{ pass}\times 64\text{ exp}$) for full-stack RL & \textcolor{reportnavy}{\textbf{Edit:}} SGLang TP2 rollout, token packing, ref-KL elision, MoE ops. \textcolor{tealc}{\textbf{Verify:}} precision \& functional gates; e2e $\text{tok/s}$, \texttt{Train MFU}. \\
\rowcolor{scenteal}
\multirow{-5}{*}{\renewcommand{\arraystretch}{0.95}\begin{tabular}{@{}c@{}}\textbf{\color{reportnavy}New Model}\\\textbf{\color{reportnavy}Support \& Opt.}\end{tabular}} & \textbf{\texttt{Phi-4-mini}} & \textcolor{tealc}{\textbf{$8{\times}\text{H20-141G}$}} & Onboard \& optimize LongRoPE (3.8B) model for full-stack GRPO RL & \textcolor{reportnavy}{\textbf{Edit:}} Resident SGLang TP1, no-offload actor, FlashAttn/ops. \textcolor{tealc}{\textbf{Verify:}} precision \& functional gates; e2e $\text{tok/s}$, \texttt{Train MFU}. \\
\midrule
\rowcolor{scenviolet}
\renewcommand{\arraystretch}{0.95}\begin{tabular}{@{}c@{}}\textbf{\color{reportnavy}New Algorithm}\\\textbf{\color{reportnavy}Support \& Opt.}\end{tabular} & \textbf{\texttt{Clip-Cov}} RL & \textcolor{tealc}{\textbf{$8{\times}\text{H20-141G}$}} & Support \& optimize covariance-clipped RL objective from scratch & \textcolor{reportnavy}{\textbf{Edit:}} Fused Clip-Cov loss, resident SGLang TP1, ref-KL elision. \textcolor{tealc}{\textbf{Verify:}} precision \& algorithm gates; e2e $\text{tok/s}$, \texttt{Train MFU}. \\
\midrule
\rowcolor{scenamber}
\renewcommand{\arraystretch}{0.95}\begin{tabular}{@{}c@{}}\textbf{\color{reportnavy}Scenario}\\\textbf{\color{reportnavy}Adaptation}\end{tabular} & \textbf{\texttt{SQuAD}} QA & \textcolor{tealc}{\textbf{$8{\times}\text{H20-141G}$}} & Data RSI: \texttt{DeepSeek-V4.1} synthesizes, audits, and filters 4,096 QA pairs (128 passages) to iteratively retrain \texttt{Qwen3-0.6B} & \textcolor{reportnavy}{\textbf{Edit:}} Passage targeting, QA synthesis, dedup/semantic audit \& SFT recipe. \textcolor{tealc}{\textbf{Verify:}} data-integrity \& blind-feedback gates; Val F1. \\
\bottomrule
\end{tabular}}
\end{table}

\begin{figure}[t]
\centering
\includegraphics[width=\linewidth]{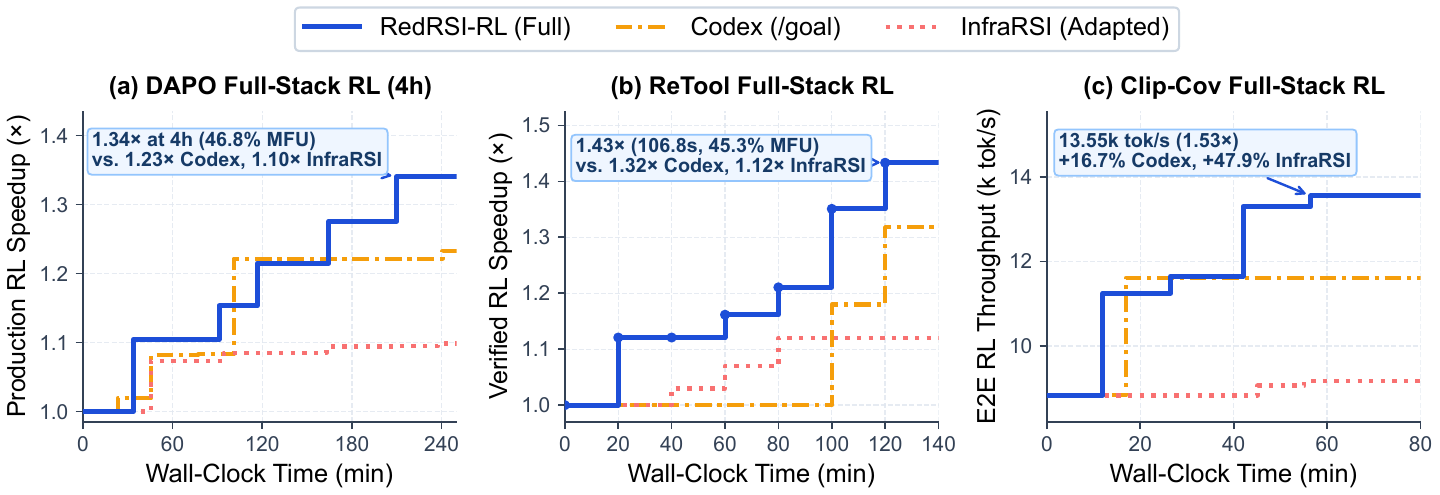}
\caption{\textbf{Representative optimization trajectories on full-stack \texttt{Relax} RL workloads.} \textbf{(a)} 4-hour \texttt{DAPO} ($8{\times}\text{H800}$), \textbf{(b)} \texttt{ReTool} multi-turn RL ($8{\times}\text{H800}$), and \textbf{(c)} \texttt{Clip-Cov} RL ($8{\times}\text{H20-141G}$).}
\label{fig:exp1_trajectories}
\end{figure}

\paragraph{Testbed, Workloads \& Metrics.}
\Cref{tab:clusters,tab:task_taxonomy} summarize our three uncontended 8-GPU Hopper clusters ($24$ GPUs total, plus a 16-NPU Huawei Ascend~910C cluster C4 evaluated in \Cref{sec:eval_main,app:obs_traces}) and six controlled benchmarks across four post-training RSI scenarios: \textbf{(I) Training Acceleration}, \textbf{(II) New Model Support \& Optimization}, \textbf{(III) New Algorithm Support \& Optimization}, and \textbf{(IV) Scenario Adaptation}. All five RL workloads are evaluated end-to-end on the production \texttt{Relax} (\texttt{Ray + SGLang + Megatron-LM}) stack at strictly matched global batch sizes using frozen official evaluators. Alongside end-to-end step latency ($\text{s/step}$) or steady-state end-to-end throughput ($\text{e2e tok/s}$), we report native Megatron training-stage Model FLOPs Utilization (\texttt{Train MFU}, under the standard $6P$ non-padded FLOPs convention excluding recomputation), decoupled from memory-bound rollout decoding:
\begin{equation}
  \text{Train MFU} = \frac{\text{FLOPs}_{\text{actor}}}{N_{\text{GPU}} \cdot \text{PeakBF16}_{\text{HW}} \cdot T_{\text{actor\_train}}},
\label{eq:mfu_obj}
\end{equation}
while the data-curation workload (\texttt{SQuAD} QA) reports held-out student validation F1 (full workload details in \Cref{app:eval_details}).

\paragraph{Baselines \& Evaluation Protocol.}
We compare \method\ and its ablations against single-agent \texttt{Codex(/goal)} and post-training-adapted \texttt{InfraRSI}. All methods start from the same seed commit $\theta_0$ and frozen LLM backbone (\texttt{gpt-6.2-sol}, high reasoning effort), and are evaluated under identical verification gates, acceptance criteria, and round/wall-clock budgets (\Cref{app:eval_details}).

\subsection{End-to-End Main Results}
\label{sec:eval_main}

\begin{table}[t]
\centering
\caption{\textbf{Controlled end-to-end comparison across four post-training RSI scenarios.} ``Proposals'' counts explored candidates within matched budget; ``TTT Gain'' measures speedup over \texttt{Codex(/goal)} to reach matched performance; ``Train MFU'' reports training-stage MFU on full-stack \texttt{Relax} RL workloads (accounting details in \Cref{app:eval_details}).}
\label{tab:main_results}
{\footnotesize
\setlength{\tabcolsep}{3.1pt}
\renewcommand{\arraystretch}{1.14}
\begin{tabular*}{\linewidth}{@{\extracolsep{\fill}}llccccccc}
\toprule
\textbf{Workload \& Cluster} & \textbf{Method} & \textbf{Gates} & \textbf{Base / Ref} & \textbf{Best Verified} & \textbf{Gain} & \textbf{Train MFU} & \textbf{Proposals} & \textbf{TTT Gain} \\
\midrule
\rowcolor{catband}
\multicolumn{9}{l}{\textbf{\color{reportnavy}I. Training Acceleration (\texttt{DAPO}, \texttt{ReTool})}} \\
\midrule
  & \texttt{InfraRSI} (Adapted) & Pass & 139.95 s & 127.39 s & 1.10$\times$ & 39.5\% & 10 & --- \\
  & \texttt{Codex(/goal)} & Pass & 139.95 s & 113.52 s & 1.23$\times$ & 41.1\% & 16 & 1.00$\times$ \\
\rowcolor{oursrow}
\cellcolor{white}\multirow{-3}{*}{\shortstack[l]{\texttt{DAPO}\\(C1)}}
  & \textbf{\method\ (Ours)} & \textbf{Pass} & 139.95 s & \textbf{104.39 s} & \textbf{1.34$\times$} & \textbf{46.8\%} & \textbf{26} & \textbf{1.32$\times$} \\
\cmidrule(lr){1-9}
  & \texttt{InfraRSI} (Adapted) & Pass & 153.07 s & 136.64 s & 1.12$\times$ & 31.5\% & 4 & --- \\
  & \texttt{Codex(/goal)} & Pass & 153.07 s & 116.12 s & 1.32$\times$ & 35.1\% & 14 & 1.00$\times$ \\
\rowcolor{oursrow}
\cellcolor{white}\multirow{-3}{*}{\shortstack[l]{\texttt{ReTool}\\(C1)}}
  & \textbf{\method\ (Ours)} & \textbf{Pass} & 153.07 s & \textbf{106.80 s} & \textbf{1.43$\times$} & \textbf{45.3\%} & \textbf{16} & \textbf{1.20$\times$} \\
\midrule
\rowcolor{catband}
\multicolumn{9}{l}{\textbf{\color{reportnavy}II. New Model Support \& Optimization (\texttt{Inkling-2-Mini}, \texttt{Phi-4-mini})}} \\
\midrule
  & \texttt{InfraRSI} (Adapted) & 6/6 & 1.06k tok/s & 1.06k tok/s & 1.00$\times$ & 19.4\% & 17 & --- \\
  & \texttt{Codex(/goal)} & 6/6 & 1.06k tok/s & 1.11k tok/s & 1.04$\times$ & 23.8\% & 25 & 1.00$\times$ \\
\rowcolor{oursrow}
\cellcolor{white}\multirow{-3}{*}{\shortstack[l]{\texttt{Inkling-2-Mini}\\(C3)}}
  & \textbf{\method\ (Ours)} & \textbf{6/6} & 1.06k tok/s & \textbf{3.37k tok/s} & \textbf{3.18$\times$} & \textbf{27.2\%} & \textbf{63} & \textbf{1.85$\times$} \\
\cmidrule(lr){1-9}
  & \texttt{InfraRSI} (Adapted) & 7/7 & 5.18k tok/s & 5.67k tok/s & 1.09$\times$ & 28.0\% & 10 & --- \\
  & \texttt{Codex(/goal)} & 7/7 & 5.18k tok/s & 5.65k tok/s & 1.09$\times$ & 28.0\% & 10 & 1.00$\times$ \\
\rowcolor{oursrow}
\cellcolor{white}\multirow{-3}{*}{\shortstack[l]{\texttt{Phi-4-mini}\\(C2)}}
  & \textbf{\method\ (Ours)} & \textbf{7/7} & 5.18k tok/s & \textbf{11.39k tok/s} & \textbf{2.20$\times$} & \textbf{54.8\%} & \textbf{28} & \textbf{3.31$\times$} \\
\midrule
\rowcolor{catband}
\multicolumn{9}{l}{\textbf{\color{reportnavy}III. New Algorithm Support \& Optimization (\texttt{Clip-Cov} RL)}} \\
\midrule
  & \texttt{InfraRSI} (Adapted) & 4/4 & 8.83k tok/s & 9.16k tok/s & 1.04$\times$ & --- & 4 & --- \\
  & \texttt{Codex(/goal)} & 4/4 & 8.83k tok/s & 11.61k tok/s & 1.31$\times$ & --- & 3 & 1.00$\times$ \\
\rowcolor{oursrow}
\cellcolor{white}\multirow{-3}{*}{\shortstack[l]{\texttt{Clip-Cov}\\(C2)}}
  & \textbf{\method\ (Ours)} & \textbf{4/4} & 8.83k tok/s & \textbf{13.55k tok/s} & \textbf{1.53$\times$} & \textbf{---} & \textbf{28} & \textbf{3.42$\times$} \\
\midrule
\rowcolor{catband}
\multicolumn{9}{l}{\textbf{\color{reportnavy}IV. Scenario Adaptation (\texttt{SQuAD} Synthetic QA Data Generation)}} \\
\midrule
  & \texttt{InfraRSI} (Adapted) & 3/3 & 5.66\% F1 & 26.65\% F1 & 4.71$\times$ & --- & 10 & --- \\
  & \texttt{Codex(/goal)} & 3/3 & 5.66\% F1 & 33.71\% F1 & 5.96$\times$ & --- & 10 & 1.00$\times$ \\
\rowcolor{oursrow}
\cellcolor{white}\multirow{-3}{*}{\shortstack[l]{\texttt{SQuAD QA}\\(C2)}}
  & \textbf{\method\ (Ours)} & \textbf{3/3} & 5.66\% F1 & \textbf{36.92\% F1} & \textbf{6.52$\times$} & \textbf{---} & \textbf{30} & \textbf{2.00$\times$} \\
\bottomrule
\end{tabular*}}
\end{table}

\begin{figure}[t]
\centering
\includegraphics[width=\linewidth]{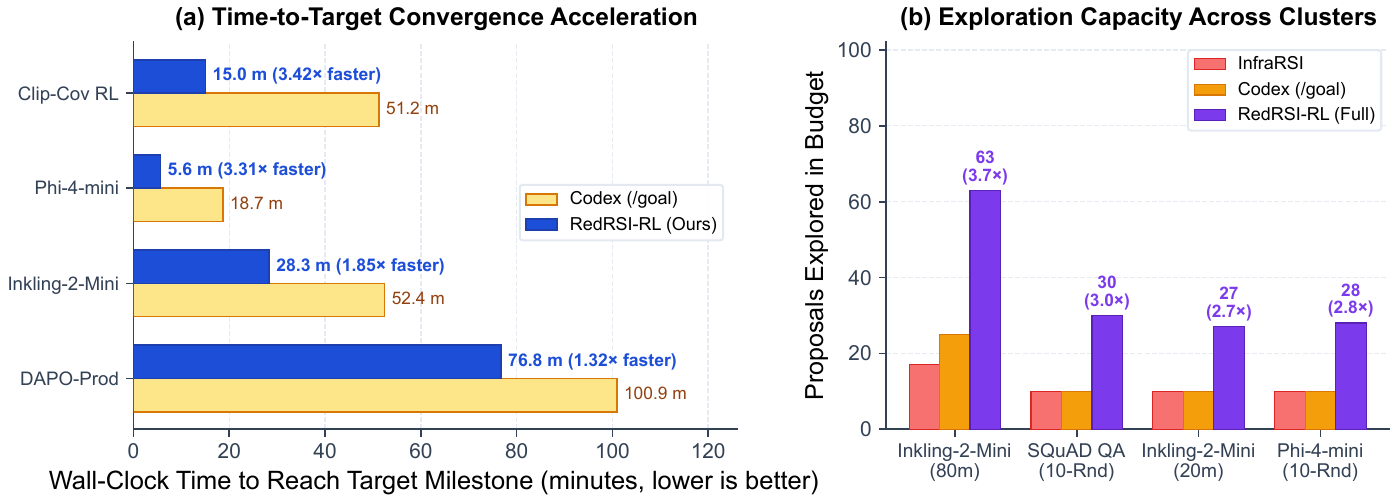}
\caption{\textbf{Convergence speed and exploration capacity across clusters.} \textbf{(a)} Time-to-target to reach matched milestones ($1.32\times$--$3.42\times$ faster). \textbf{(b)} Candidate proposals explored within identical budgets ($2.5\times$--$3.7\times$ higher).}
\label{fig:exp1_velocity}
\end{figure}

\Cref{tab:main_results} summarizes end-to-end performance across all four RSI scenarios and six workloads, while \Cref{fig:exp1_trajectories} and \Cref{fig:exp1_velocity} visualize optimization trajectories, time-to-target speedups, and exploration capacity.

\paragraph{Training Acceleration.}
In the time-aligned 4-hour \texttt{DAPO} full-stack production RL experiment (\Cref{fig:exp1_trajectories}a), \method\ combines resident Megatron actor states, idle reference-KL elision, Triton kernel fusion (\texttt{exact\_swiglu}, response logit partitioning, fused log-prob/entropy), and $4{\times}\text{TP2}$ SGLang tuning to reduce step latency to \textbf{104.39\,s} (\textbf{1.34$\times$}, \textbf{46.8\%} \texttt{Train MFU}, $16.64\text{k tok/s}$), decisively outperforming \texttt{Codex(/goal)} ($113.52\,\text{s}$, $1.23\times$, $41.1\%$ MFU) and \texttt{InfraRSI} ($127.39\,\text{s}$, $1.10\times$, $39.5\%$ MFU), and surpassing \texttt{Codex(/goal)}'s 2-hour endpoint \textbf{1.32$\times$ faster} (\Cref{fig:exp1_velocity}a). In the \texttt{ReTool} full-stack agentic RL experiment ($8{\times}\text{H800}$, $\text{GBS}=1024$, \Cref{fig:exp1_trajectories}b), co-optimizing TP4 resident SGLang rollout with LPM prefix scheduling, block-7 activation recomputation, Triton kernel fusion, and a 128-worker async sandbox pool cuts step latency from $153.07\,\text{s}$ to \textbf{106.80\,s} (\textbf{1.43$\times$}, \textbf{45.3\%} Train MFU, $9.59\text{ samples/s}$), decisively outperforming both \texttt{Codex(/goal)} ($116.12\,\text{s}$, $1.32\times$, $35.1\%$ MFU) and \texttt{InfraRSI} ($136.64\,\text{s}$, $1.12\times$, $31.5\%$ MFU).

\begin{figure}[t]
\centering
\includegraphics[width=\linewidth]{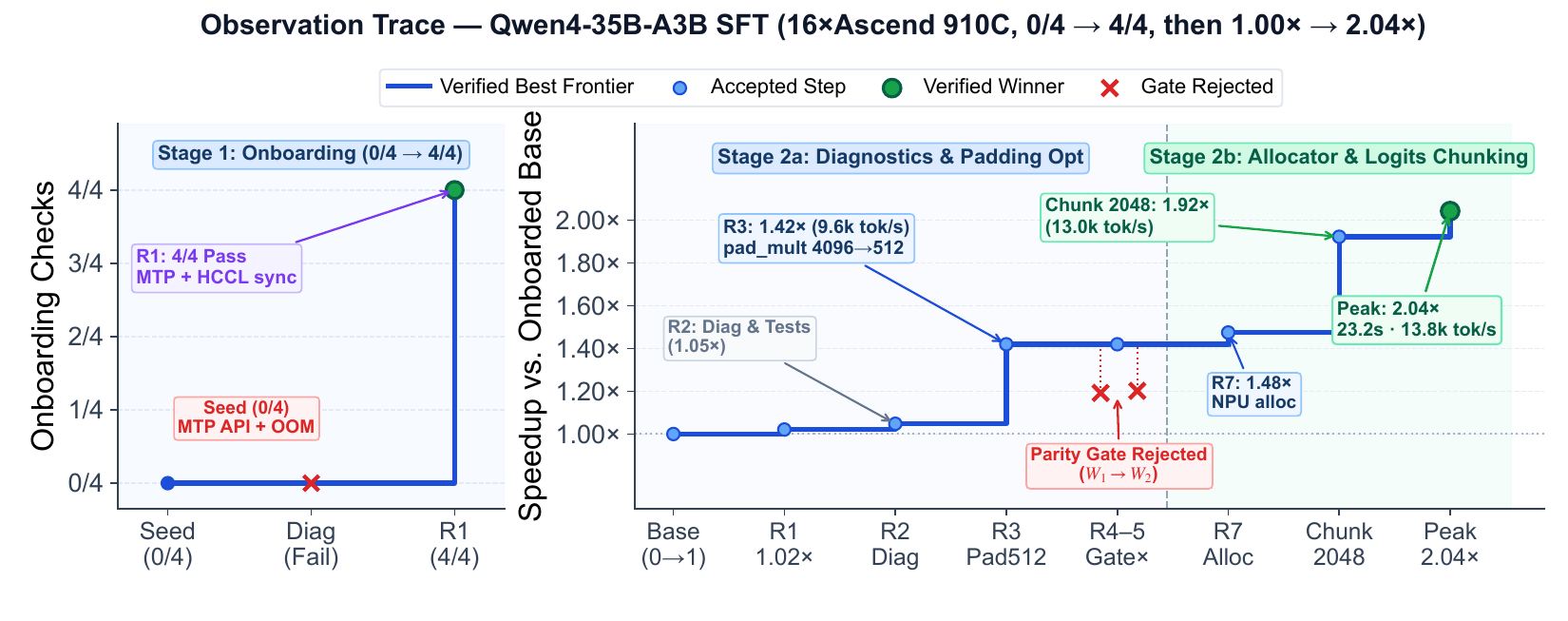}
\caption{\textbf{Representative end-to-end \method\ trace (\texttt{Qwen4-35B-A3B} SFT on $16{\times}\text{Ascend~910C}$, Cluster~C4).} \method\ clears four onboarding blockers ($0/4{\rightarrow}4/4$, left) and stacks runtime optimizations to reach $2.04\times$ speedup (right) while rejecting two invalid candidates ($\times$; details in \Cref{app:obs_traces}).}
\label{fig:main_qwen4_npu}
\end{figure}

\paragraph{New Model Support \& Optimization.}
In the \texttt{Inkling-2-Mini} Looped-MoE full-stack 8-GPU \texttt{Relax} (\texttt{Ray+SGLang+Megatron-LM}) RL experiment ($8{\times}\text{H20-96G}$, C3), all three frameworks clear all $6/6$ onboarding gates, with \method\ co-optimizing $4{\times}\text{TP2}$ SGLang rollout, dynamic token packing, and idle reference-KL elision to reach \textbf{3.37k e2e tok/s} (\textbf{3.18$\times$} over the $1.06\text{k}$ full-stack baseline, \textbf{27.2\%} \texttt{Train MFU} vs.\ $15.2\%$ Base), decisively outperforming \texttt{Codex(/goal)} ($1.11\text{k}$, $1.04\times$, $23.8\%$ MFU) and \texttt{InfraRSI} ($1.06\text{k}$, $1.00\times$, $19.4\%$ MFU). In the \texttt{Phi-4-mini} full-stack \texttt{Relax} RL experiment ($8{\times}\text{H20-141G}$, C2), all three methods clear all $7/7$ onboarding gates and matched validation-loss checks, with \method\ co-optimizing resident $8{\times}\text{TP1}$ SGLang rollout, \texttt{--no-offload} Megatron actor, \texttt{flash\_attn\_varlen\_func}, Hopper TensorCore BF16 reduction, and idle ref-KL elision to reach \textbf{11.39k e2e tok/s} (\textbf{2.20$\times$} over the $5.18\text{k}$ full-stack baseline, \textbf{54.8\%} 8-GPU Train MFU), outperforming \texttt{InfraRSI} ($5.67\text{k}$, $1.09\times$, $28.0\%$ Train MFU) and \texttt{Codex(/goal)} ($5.65\text{k}$, $1.09\times$, $28.0\%$ Train MFU) by $+111$ percentage points in end-to-end throughput and nearly $2\times$ in cluster Train MFU by migrating from 4+4 disaggregated placement to resident 8-GPU colocation (on the isolated $8{\times}\text{H800}$ kernel-onboarding harness in \Cref{fig:exp2_waterfalls}b, \method\ reaches $8.09\text{k tok/s}$, $9.52\times$).

\paragraph{New Algorithm Support \& Optimization.}
In the \texttt{Clip-Cov} full-stack RL experiment (\Cref{fig:exp1_trajectories}c, $8{\times}\text{H20-141G}$), \method\ clears all $4/4$ algorithm parity gates and co-optimizes $8{\times}\text{TP1}$ resident SGLang rollout, idle reference-KL elision, and fused Clip-Cov loss to reach \textbf{13.55k e2e tok/s} (\textbf{1.53$\times$}), decisively outperforming \texttt{Codex(/goal)} ($11.61\text{k}$, $1.31\times$) and \texttt{InfraRSI} ($9.16\text{k}$, $1.04\times$).

\paragraph{Scenario Adaptation.}
Beyond infrastructure and efficiency acceleration, we further apply \method\ to autonomous data construction and filtering inside the training loop to directly improve downstream model capability. On the \texttt{SQuAD} closed-book QA benchmark ($128$ passages, $4{,}096$ synthetic QA pairs per round), \method\ closes an iterative data-RSI loop between a teacher (\texttt{DeepSeek-V4.1}) and a student (\texttt{Qwen3-0.6B}) trained on \texttt{Relax}: in each round, the agent diagnoses low-scoring passages from aggregated blind feedback, selectively rewrites weak passages while reusing verified ones, enforces hard data-integrity checks (quota, deduplication, and passage-grounded spans) alongside semantic auditing and targeted rework, and retrains the student model under strict promotion gates. Without exposing evaluation questions to the teacher, \method\ steadily lifts student accuracy from $5.66\%$ to \textbf{36.92\% Val F1} (\textbf{6.52$\times$}, \textbf{2.00$\times$} faster TTT), outperforming both \texttt{Codex(/goal)} ($33.71\%$) and adapted \texttt{InfraRSI} ($26.65\%$; full Data-RSI protocol in \Cref{app:data_rsi}).

\paragraph{Representative End-to-End Trace (\texttt{Qwen4-35B-A3B} SFT on $16{\times}\text{Ascend~910C}$).}
To illustrate a complete end-to-end RSI run in practice, \Cref{fig:main_qwen4_npu} traces \method\ on \texttt{Qwen4-35B-A3B} SFT over $16{\times}\text{Huawei Ascend~910C}$ (Cluster~C4). Starting from a broken initial setup ($0/4$ checks), \method\ resolves four onboarding blockers ($45.36\,\text{s/step}$) and then composes padding alignment, allocator/cache tuning, and chunked-logits optimizations under self-evolved workflows to reach a verified \textbf{$2.04\times$} speedup ($23.22\,\text{s/step}$, $13{,}782\,\text{tok/s}$) while parity gates reject two invalid candidates. Detailed round-by-round traces for \texttt{Qwen4-35B-A3B} SFT, \texttt{Phi-4-mini}, and \texttt{ReTool} appear in \Cref{app:obs_traces,app:trace_tables}.

\subsection{Workflow Self-Evolution}
\label{sec:eval_algo}

\begin{figure}[t]
\centering
\includegraphics[width=\linewidth]{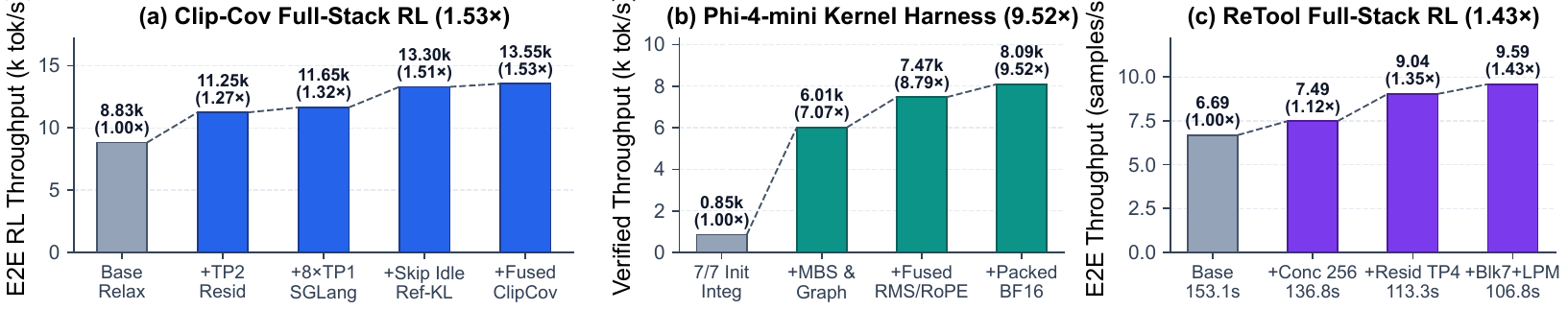}
\caption{\textbf{Autonomous multi-stage optimization waterfalls discovered by \method.} Verified parity-passing promotions across \textbf{(a)} \texttt{Clip-Cov} RL ($1.53\times$), \textbf{(b)} \texttt{Phi-4-mini} kernel-onboarding harness ($9.52\times$), and \textbf{(c)} \texttt{ReTool} RL ($1.43\times$).}
\label{fig:exp2_waterfalls}
\end{figure}

\begin{figure}[t]
\centering
\includegraphics[width=\linewidth]{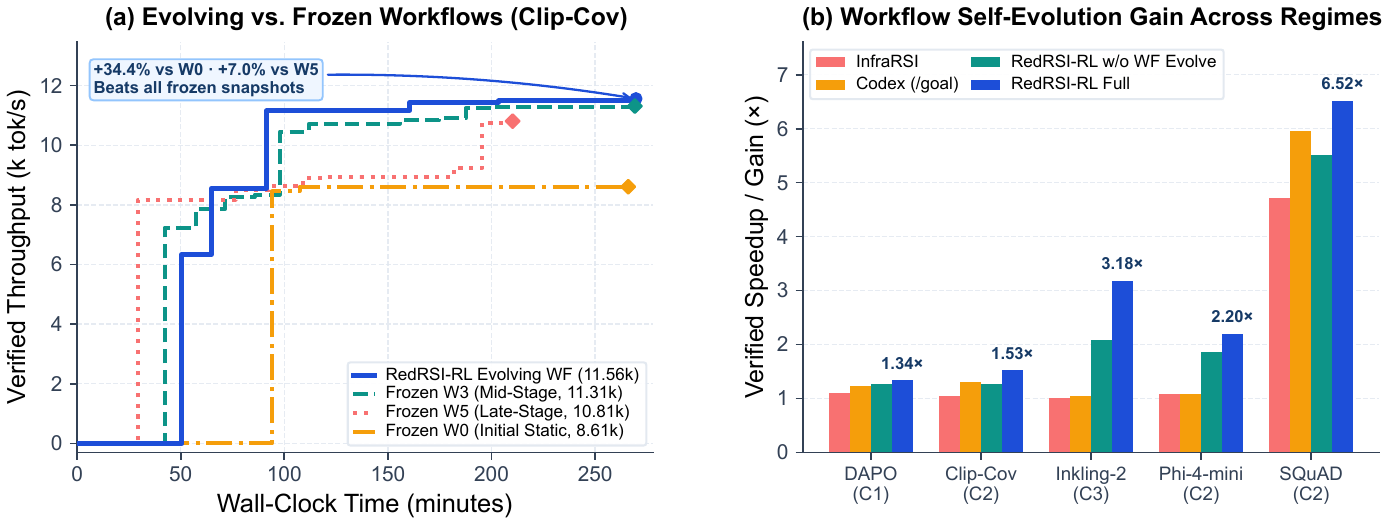}
\caption{\textbf{Workflow self-evolution ablations.} \textbf{(a)} Continuous workflow evolution outperforms frozen initial ($W_0$), mid-stage ($W_3$), and late-stage ($W_5$) snapshots on \texttt{Clip-Cov} RL. \textbf{(b)} End-to-end gain comparison across five workloads.}
\label{fig:exp2_ablation}
\end{figure}

To understand how \method\ discovers deep cross-layer optimizations while avoiding static-workflow stagnation, \Cref{fig:exp2_waterfalls} traces three autonomous optimization chains and \Cref{fig:exp2_ablation} isolates \textbf{\method\ Full} against \textbf{\method\ w/o WF Evolve} (freezing the workflow at $W_0$ while keeping parallel agent execution, conflict-free branch merging, and runtime hot-swap stack identical).

\paragraph{Autonomous Cross-Stack Optimization Waterfalls (\Cref{fig:exp2_waterfalls}).}
\begin{itemize}[leftmargin=1.5em,itemsep=2pt,topsep=2pt]
  \item \textbf{Case 1 --- \texttt{Clip-Cov} Full-Stack RL ($1.53\times$, \Cref{fig:exp2_waterfalls}a):} From $8.83\text{k e2e tok/s}$, \method\ moves to resident $8{\times}\text{TP1}$ SGLang/Megatron, elides idle reference-KL passes ($\beta_{\text{KL}}=0$), and fuses covariance clipping to reach \textbf{13.55k e2e tok/s ($1.53\times$)}.
  \item \textbf{Case 2 --- \texttt{Phi-4-mini} Kernel-Onboarding Harness ($9.52\times$, \Cref{fig:exp2_waterfalls}b):} From $0.85\text{k tok/s}$ ($7/7$ gates), \method\ jointly tunes micro-batching and CUDA Graphs ($6.01\text{k}$), fuses Triton RMSNorm/RoPE ($7.47\text{k}$), and optimizes packed BF16/AdamW to reach \textbf{8.09k tok/s} at $0.0$ logit error.
  \item \textbf{Case 3 --- \texttt{ReTool} Full-Stack RL ($1.43\times$, \Cref{fig:exp2_waterfalls}c):} From $153.07\,\text{s/step}$ ($6.69\text{ samples/s}$), \method\ raises rollout concurrency to $256$, keeps TP4 SGLang engines resident, and combines LPM scheduling, block-7 recomputation, and a 128-worker sandbox pool to reach \textbf{106.80\,s/step ($9.59\text{ samples/s}$, $45.3\%$ \texttt{Train MFU})}.
\end{itemize}

\paragraph{Workflow Self-Evolution Ablations (\Cref{fig:exp2_ablation}).}
No single static workflow---whether initial ($W_0$), mid-stage ($W_3$), or late-stage ($W_5$)---matches continuous workflow evolution. On \texttt{Clip-Cov} (\Cref{fig:exp2_ablation}a), freezing the initial workflow $W_0$ spends $94.1\,\text{min}$ clearing onboarding gates and stalls at $8.61\text{k tok/s}$ over 4.5\,h; replaying the mid-stage evolved snapshot $W_3$ without evolution climbs steadily across 10 plateaus to $11.31\text{k}$ but lags behind continuous evolution throughout; and replaying the late-stage snapshot $W_5$ from scratch is over-specialized ($10.81\text{k}$). Continuous workflow evolution climbs across 8 plateaus to \textbf{11.56k tok/s} ($+34.4\%$ over $W_0$, $+7.0\%$ over $W_5$). Across all five regimes (\Cref{fig:exp2_ablation}b), disabling workflow evolution consistently degrades verified end-to-end gain: \texttt{DAPO} drops from $1.34\times \rightarrow 1.26\times$, \texttt{Clip-Cov} from $1.53\times \rightarrow 1.27\times$, \texttt{Inkling-2-Mini} from $3.18\times \rightarrow 2.08\times$, \texttt{Phi-4-mini} from $2.20\times \rightarrow 1.86\times$, and \texttt{SQuAD} from $6.52\times \rightarrow 5.51\times$ ($36.92\% \rightarrow 31.19\%$ Val F1). To inspect the fine-grained sequence of autonomous code patches, stage transitions, and gate interceptions in detail, \Cref{app:obs_traces} presents three standalone single-run observation traces on \texttt{Phi-4-mini}, \texttt{ReTool}, and \texttt{Qwen4-35B-A3B} SFT.

\subsection{Parallel Agent Execution \& Overlap}
\label{sec:eval_sys}

\begin{table}[!htbp]
\centering
\caption{\textbf{Multi-agent scheduling effectiveness on the 20-minute (10-round) \texttt{Inkling-2-Mini} trace.} ``Merge Conflicts'' reports pairwise edit collision rate across Rounds~2--10 (``---'' for serial baselines).}
\label{tab:group3_sched}
{\footnotesize
\setlength{\tabcolsep}{3.6pt}
\renewcommand{\arraystretch}{1.14}
\begin{tabular*}{\linewidth}{@{\extracolsep{\fill}}lccccc}
\toprule
\textbf{Method} & \textbf{Valid / Total} & \textbf{Valid Rate} & \textbf{Abort Rate} & \textbf{Merge Conflicts} & \textbf{Final Throughput} \\
\midrule
\texttt{InfraRSI} (Serial) & 3 / 4 & 0.16 / min & 25.0\% & --- & 31.8k tok/s \\
\texttt{Codex(/goal)} (Serial) & 9 / 10 & 0.86 / min & 10.0\% & --- & 34.2k tok/s \\
\method\ (Naive Parallel) & 8 / 15 & 0.42 / min & 46.7\% & 25.0\% & 44.8k tok/s \\
\rowcolor{oursrow}
\textbf{\method\ (Full)} & \textbf{23 / 27} & \textbf{1.06 / min} & \textbf{14.8\%} & \textbf{0\%} & \textbf{48.8k tok/s} \\
\bottomrule
\end{tabular*}}
\end{table}

\begin{figure}[t]
\centering
\includegraphics[width=\linewidth]{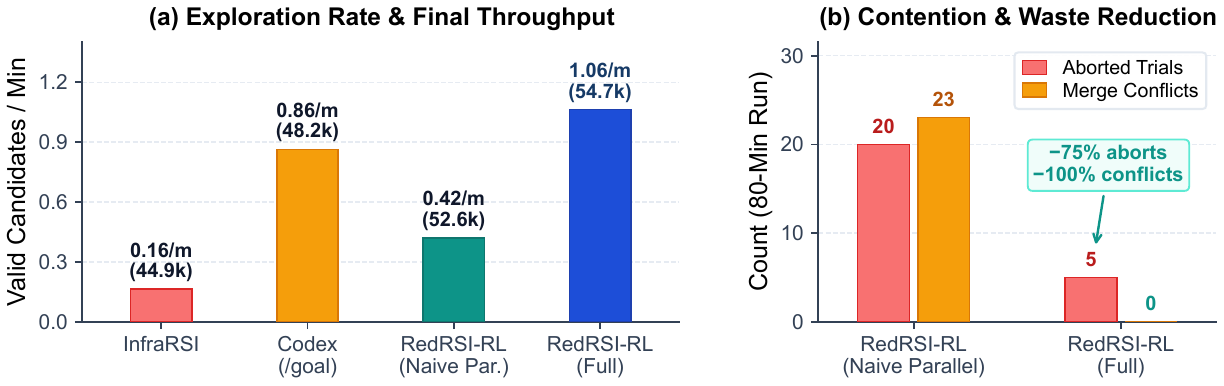}
\caption{\textbf{Parallel agent execution and overlap on \texttt{Inkling-2-Mini}.} \textbf{(a)} Valid exploration rate and 80-min throughput scaling. \textbf{(b)} Aborted trials ($-75\%$) and merge conflicts ($23{\rightarrow}0$) over $80\,\text{min}$.}
\label{fig:exp3_scheduler}
\end{figure}

\Cref{tab:group3_sched} and \Cref{fig:exp3_scheduler} compare serial execution, naive multi-agent parallelism, and \method's closed-loop parallel pipeline on \texttt{Inkling-2-Mini}.

\paragraph{Higher Exploration Throughput via Async Overlap \& Tiered Slicing.}
Under serial 8-GPU locks, \texttt{InfraRSI} ($3/4$ valid, $0.16\,\text{valid/min}$) and \texttt{Codex(/goal)} ($9/10$ valid, $0.86\,\text{valid/min}$) leave GPUs idle during LLM reasoning. By overlapping asynchronous multi-agent synthesis with active GPU evaluations and packing lightweight probes onto aligned NVLink pairs, \method\ validates \textbf{23 / 27 candidates} (\textbf{2.88$\times$} more valid candidates than naive parallel's $8/15$, at $1.06\,\text{valid/min}$ or $2.52\times$ higher rate) and reaches \textbf{48.8k tok/s} in $20\,\text{min}$ (scaling to $54.7\text{k tok/s}$ over $80\,\text{min}$).

\paragraph{Zero Merge Conflicts via Closed-Loop Telemetry Feedback.}
After Round~1 detects an initial $25.0\%$ edit conflict on the shared model definition, feeding execution telemetry $\mathbf{\Psi}_1$ back into the workflow evolver partitions subsequent rounds into four disjoint module scopes (MoE experts, short-convolution/attention, normalization/head, and configuration) with fast pre-filters. The abort rate drops from $46.7\%$ to \textbf{14.8\%} ($-68\%$ over $20\,\text{min}$; $-75\%$ aborted trials, $20{\rightarrow}5$, over $80\,\text{min}$) and pairwise merge conflicts drop to \textbf{0\% across Rounds~2--10} ($0$ vs.\ $23$ conflicts over $80\,\text{min}$).

\subsection{In-Engine Hot-Tuning}
\label{sec:eval_autotune}

\begin{figure}[t]
\centering
\includegraphics[width=\linewidth]{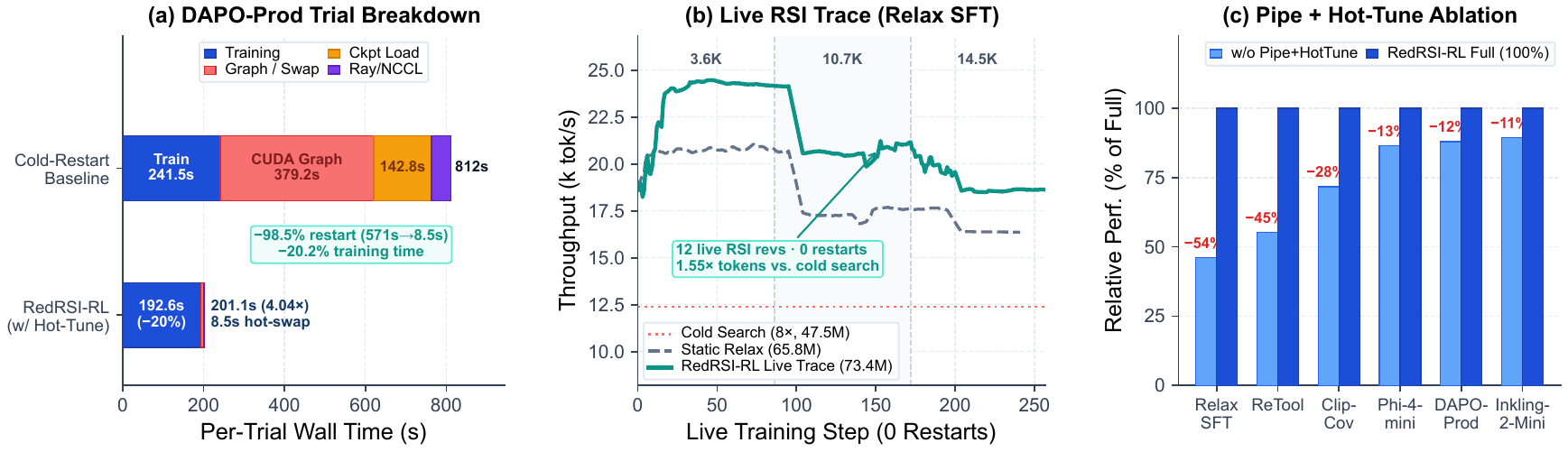}
\caption{\textbf{In-engine \texttt{Relax} hot-tuning evaluation.} \textbf{(a)} Per-trial overhead breakdown on \texttt{DAPO-Prod} ($4.04\times$ faster trial, $-98.5\%$ restart overhead). \textbf{(b)} 65-min live 3-stage SFT trace ($1.12\times$ vs.\ static; $1.55\times$ vs.\ cold search). \textbf{(c)} End-to-end ablation across six workloads.}
\label{fig:exp4_hotswap_sft}
\end{figure}

Finally, \Cref{fig:exp4_hotswap_sft} evaluates per-trial restart overhead elimination, multi-stage SFT/MoE hot-tuning, online RL rollout adaptation, and end-to-end ablations, explicitly separating \emph{full-job restarts}, \emph{training worker rebuilds}, and \emph{inference replica rebuilds}.

\paragraph{Per-Trial Breakdown \& 3-Stage SFT Hot-Tuning (\Cref{fig:exp4_hotswap_sft}a,b).}
Decomposing \texttt{DAPO-Prod} RL trials (\Cref{fig:exp4_hotswap_sft}a), legacy cold restarts spend $570.6\,\text{s}$ ($70.3\%$ of $812.1\,\text{s}$) on Ray/NCCL initialization ($48.6\,\text{s}$), checkpoint reloading ($142.8\,\text{s}$), and full CUDA Graph warmup ($379.2\,\text{s}$). Under Tier-2 fixed-topology hot-tuning, keeping training workers, weights, and optimizer states resident eliminates full-job initialization and reload, slashes operator trials to \textbf{8.5\,s} via sub-graph CUDA Graph recapture ($2.91\,\text{s}$ for packing/policy refreshes and $3.38\,\text{s}$ for rollbacks; \textbf{$-98.5\%$} restart overhead), and cuts actual training compute by \textbf{20.2\%} (\textbf{4.04$\times$} faster per trial). \Cref{fig:exp4_hotswap_sft}b traces a 65-minute hot-tuning run inside a live \texttt{Relax} SFT job across three sequence-length stages ($3.6\text{K}{\rightarrow}14.5\text{K}$): applying $12$ live revisions (synthesized Triton kernels plus dynamic TP/CP and packing updates) with \textbf{0 full-job restarts} trains \textbf{73.44M tokens}---\textbf{1.12$\times$} over static single-config execution ($65.81\text{M}$ tokens) and \textbf{1.55$\times$} over 8-restart cold search ($47.51\text{M}$ tokens). On the 68-step \texttt{Qwen3-4B} SFT diagnostic, $10$ hot-tuned revisions reach $9.00\text{k tok/s}$ amortized throughput: \textbf{3.64$\times$} over static execution ($2.47\text{k}$) and \textbf{9.27$\times$} over 3-spawn cold search ($0.97\text{k}$).

\paragraph{Online RL Rollout Hot-Tuning, MoE Curriculum \& End-to-End Ablation (\Cref{fig:exp4_hotswap_sft}c).}
On live $8{\times}\text{H800}$ \texttt{Relax} RL rollouts, \method\ performs true online hot-tuning without interrupting training: in hybrid mode, Tier-1 in-place concurrency and refill updates (\texttt{max\_running\_requests} $4{\rightarrow}32$, weight sync $1{\rightarrow}2$, refill $8{\rightarrow}16$) require \textbf{0 inference replica rebuilds} and reduce mean rollout latency from $9.98\,\text{s}$ (static steady mean) to \textbf{2.75\,s} (\textbf{3.64$\times$} steady-state speedup); in fully-async mode, Tier-3 live topology switching ($4{\times}\text{TP1}{\rightarrow}2{\times}\text{TP2}$) drains requests and rebuilds SGLang replicas in two batches ($167.4\,\text{s}$ switch, $0$ full-job restarts, $3.38\,\text{s}$ pool rollback) to cut warm rollout latency from $10.65\,\text{s}$ to \textbf{5.46\,s} (\textbf{1.95$\times$}). On the 320-step \texttt{Inkling-2-Mini} sequence curriculum ($1\text{K}{\rightarrow}4\text{K}$, matched total token workload across both arms), $11$ hot-swaps, proactive HBM guards, and $2$ automatic rollbacks cut end-to-end wall time from $91.33$ to \textbf{15.00\,min} (\textbf{6.09$\times$} wall-clock speedup; steady-state per-step throughput reaches $47.12\text{k}$ vs.\ $6.35\text{k tok/s}$, $7.42\times$, measured over active training steps excluding transition overhead). Across all six benchmarks (\Cref{fig:exp4_hotswap_sft}c), disabling asynchronous pipeline scheduling and in-engine hot-tuning (\textbf{\method\ w/o Pipe+HotTune}) consistently degrades performance by \textbf{11\%--54\%}---\texttt{Relax} SFT ($-54\%$), \texttt{ReTool} ($-45\%$), \texttt{Clip-Cov} ($-28\%$, $2.16\times$ slower convergence), \texttt{Phi-4-mini} ($-13\%$), \texttt{DAPO-Prod} ($-12\%$), and \texttt{Inkling-2-Mini} ($-11\%$).

\FloatBarrier
\section{Related Work}
\label{sec:related}

\paragraph{Recursive Self-Improvement \& Infrastructure Optimization Agents.}
Evolutionary coding systems such as \texttt{AlphaEvolve} \citep{novikov2025alphaevolve} and \texttt{Darwin G\"odel Machine} \citep{zhang2025dgm} demonstrate open-ended code synthesis on self-contained algorithmic kernels, while general autonomous coding loops (\texttt{Codex}) operate as a single goal-seeking agent over one worktree without a multi-agent execution graph, distributed GPU slice management, or in-engine hot-tuning hooks. Closest to our domain, \texttt{InfraRSI} \citep{infrarsi2025prior} introduces a fixed five-stage workflow with compositional knob/code search (\texttt{B-Comp}) for single-engine distributed training scripts. However, \texttt{InfraRSI} freezes a static workflow across heterogeneous tasks (lacking from-scratch onboarding repair and cross-stage adaptation), executes candidates serially under whole-node GPU locks without multi-agent scheduling, and lacks in-engine online operator/parallelism hot-swapping. \method\ advances this frontier by co-designing self-evolving declarative workflows, parallel agent execution with asynchronous GPU overlap and closed-loop telemetry feedback, and in-engine \texttt{Relax} hot-tuning.

\paragraph{Multi-Agent Systems \& Cluster DL Scheduling vs.\ Stateful GPU RSI Orchestration.}
Software-engineering multi-agent frameworks (\texttt{MetaGPT} \citep{hong2024metagpt}, \texttt{AFlow} \citep{zhang2024aflow}) optimize prompt-graph accuracy on stateless CPU benchmarks where parallel agents incur zero hardware contention. Conversely, LLM serving schedulers (\texttt{Parrot} \citep{lin2024parrot}, \texttt{Autellix} \citep{luo2025autellix}, \texttt{TokenFlow} \citep{chen2026tokenflow}) and KV-cache reuse frameworks (\texttt{C\textsuperscript{2}KV} \citep{du2026c2kv}) optimize preemptive request scheduling and memory-efficient KV reuse for inference workloads rather than distributed multi-GPU training verifications, compiler JIT pipelines, and conflicting Git worktree edits. Cluster DL schedulers (\texttt{Gandiva} \citep{xiao2018gandiva}, \texttt{Pollux} \citep{qiao2021pollux}, \texttt{ASHA} \citep{li2020asha}) schedule long-running jobs or scalar hyperparameters without modeling code-mutating parallel agents, conflict-free branch merging, or closed-loop $\mathbf{\Psi}_t \rightarrow W_{t+1}$ workflow evolution.

\paragraph{Distributed Post-Training \& In-Engine Hot-Tuning Systems.}
Frameworks such as Megatron-LM \citep{shoeybi2019megatron}, SGLang \citep{zheng2024sglang}, vLLM \citep{kwon2023vllm}, and HybridFlow/\texttt{verl} \citep{sheng2025hybridflow} provide high-performance building blocks for RL post-training and reasoning calibration \citep{yu2025dapo,guo2025deepseekr1,cui2025clipcov,feng2025retool,hu2026smartthinker}, while Triton \citep{tillet2019triton}, FlashAttention-2 \citep{dao2024flashattention2}, and automaton-based structured decoding (\texttt{Pre\textsuperscript{3}} \citep{chen2025pre3}) accelerate individual kernels and constrained generation statically. Closer to our runtime layer, \texttt{RSInfer} \citep{wu2026rsinfer} keeps model weights resident on GPUs while hot-reloading inference engine code, and \texttt{RSIPod} (formerly \texttt{RSIBox}) \citep{haoailab2026rsipod} extends live code-reload sandboxing to training and RL---restoring Megatron weights and optimizer states after candidate trials and resending restored training weights to \texttt{veRL} inference workers. \texttt{Relax} hot-tuning complements and extends this direction for production post-training clusters by providing complete REST APIs for on-demand profiling, tuning, progressive rollout, and rollback; multi-DP A/B testing and partial-rollout failure recovery for RL rollout pools; dynamic TP/CP/EP parallelism switching across both training and inference; and multi-tier on-demand residency (including sub-graph CUDA Graph recapture for operator swaps) integrated directly into \method's self-evolving multi-agent loop.

\section{Conclusion}
\label{sec:conclusion}

We presented \method, the first recursive self-improvement (RSI) system designed for production post-training and RL infrastructure. Motivated by two intertwined bottlenecks observed in production \texttt{Relax} runs---static-workflow stagnation with uncoordinated multi-agent interference, and heavy cold-restart overhead under rigid runtime topologies---\method\ co-designs three mutually reinforcing layers: (i) a \emph{memory-driven self-evolving multi-agent workflow} backed by a persistent cross-run production memory center and dual-class verification gates; (ii) \emph{parallel agent execution and overlap} that hides agent reasoning behind active accelerator evaluations, eliminates merge collisions via scope partitioning, and feeds closed-loop execution telemetry ($\mathbf{\Psi}_t \rightarrow W_{t+1}$) back into workflow evolution; and (iii) \emph{in-engine \texttt{Relax} hot-tuning} with three-tier on-demand state residency, live operator and topology reconfiguration, and online RL rollout adaptation under exact step-boundary rollback.

Evaluated across 40 accelerators on four clusters ($24$ Hopper GPUs and $16$ Huawei Ascend~910C NPUs) spanning training acceleration, new model onboarding, new algorithm support, synthetic data curation, and live SFT/RL curricula, \method\ consistently outperforms \texttt{InfraRSI}, \texttt{Codex(/goal)}, and single-layer ablations---delivering up to $3.18\times$ full-stack RL throughput speedup, $3.42\times$ faster convergence, $0\%$ merge conflicts, $-98.5\%$ per-trial restart overhead, and a $2.04\times$ verified end-to-end speedup on Ascend~910C. Together, these results demonstrate that treating workflow orchestration, institutional tuning memory, and live training-engine control as a single co-designed loop makes autonomous infrastructure optimization practical for modern post-training and RL workloads.

\bibliographystyle{plainnat}
\bibliography{references}

\clearpage
\appendix
\section{Contributors}
\label{app:contributors}

\noindent
{\renewcommand{\arraystretch}{1.35}%
\begin{tabular}{@{}p{0.31\linewidth}p{0.31\linewidth}p{0.31\linewidth}@{}}
Junyi Chen$^{1,2,\ast,\ddagger,\dagger}$ & Juntong Wu$^{1,3,\ast,\dagger}$ & Rui Yang$^{1,\ast}$ \\
Benzhe Ning$^{1}$ & Siqi Fan$^{1,4}$ & Yifei Liu$^{1}$ \\
Junbin Pan$^{1}$ & Liujie Zhang$^{1}$ & Weihang Chen$^{1,\dagger}$ \\
\end{tabular}\par}

\medskip
\noindent{\small
$^{1}$Xiaohongshu Inc.\quad
$^{2}$Shanghai Jiao Tong University\quad
$^{3}$Peking University\\
$^{4}$University of Electronic Science and Technology of China\par}

\smallskip
\noindent{\footnotesize
$^{\ast}$Equal contribution: \textbf{Junyi Chen} (junyi.chen@sjtu.edu.cn), \textbf{Juntong Wu} (wujt@stu.pku.edu.cn), \textbf{Rui Yang} (yangrui6@xiaohongshu.com).\\
$^{\ddagger}$Project lead.\quad $^{\dagger}$Corresponding authors.\par}

\section{Extended Experimental Setup and Protocol}
\label{app:eval_details}

\paragraph{Unified Metric Accounting.}
All benchmarks in \Cref{tab:task_taxonomy,tab:main_results} follow a single, consistent metric contract:
\begin{enumerate}[leftmargin=1.5em,itemsep=2pt,topsep=2pt]
  \item \textbf{Full-Stack 8-GPU \texttt{Relax} RL Benchmarks (\texttt{DAPO}, \texttt{ReTool}, \texttt{Inkling-2-Mini}, \texttt{Phi-4-mini}, \texttt{Clip-Cov}):} All five RL workloads run complete 8-GPU \texttt{Relax} (\texttt{Ray + SGLang + Megatron-LM}) rollout--sync--actor loops at strictly matched global batch sizes, excluding one-time cold initialization. Every RL benchmark reports steady-state end-to-end step latency ($\text{s/step}$) or throughput ($\text{e2e tok/s}$) across the full RL step, and (where applicable) 8-GPU cluster training-stage MFU (\texttt{Train MFU}, \Cref{eq:mfu_obj} with $N_{\text{GPU}}=8$, using $989$\,TFLOPS BF16 peak on H800 and $148$\,TFLOPS BF16 peak on H20-96G/H20-141G) decoupled from memory-bound rollout decoding. On \texttt{Phi-4-mini}, migrating from 4+4 disaggregated placement ($4$ actor GPUs active, $28.0\%$ 8-GPU \texttt{Train MFU}) to 8-GPU resident colocation raises cluster \texttt{Train MFU} to $54.8\%$ while lifting end-to-end throughput by $2.20\times$.
  \item \textbf{Data-Curation \& Standalone Trace Benchmarks (\texttt{SQuAD} QA, \texttt{Qwen4-35B-A3B} SFT, Kernel Waterfalls):} \texttt{SQuAD} QA evaluates synthetic data construction via held-out student \texttt{Val F1} (\texttt{Train MFU} marked ``---''). Standalone single-run observation traces (\Cref{fig:main_qwen4_npu}, \Cref{app:obs_traces}) and the isolated \texttt{Phi-4-mini} kernel-onboarding waterfall (\Cref{fig:exp2_waterfalls}b) inspect autonomous multi-stage patch progression and gate interceptions separately from the fixed-budget head-to-head comparisons in \Cref{tab:main_results}.
\end{enumerate}

\paragraph{Baseline Configuration \& Evaluation Protocol Alignment.}
All evaluated arms---\textbf{\method}, \textbf{\method\ Ablations}, \textbf{\texttt{Codex(/goal)}} (an open-ended single-agent \texttt{/goal} coding loop with high reasoning effort), and \textbf{\texttt{InfraRSI}} (\texttt{v0.3.0}, the release evaluated in our experiments)---follow the same evaluation protocol:
(1) identical seed Git commit $\theta_0$;
(2) identical frozen LLM backbone (\texttt{gpt-6.2-sol}, high reasoning effort) without manual patch injection during runs;
(3) identical read-only evaluation scripts enforcing smoke runnability, task-specific numerical and functional parity checks, and steady-state throughput/\texttt{Train MFU}/F1 measurement; and
(4) matched round and wall-clock budgets.
Because the evaluated \texttt{InfraRSI} (\texttt{v0.3.0}) baseline was originally designed around stationary single-engine training optimization starting from runnable baselines with deterministic loss invariants (without multi-engine RL rollouts, from-scratch onboarding, or data curation), we adapt its harness for fair comparison on post-training tasks by wiring it to the same deterministic parity checks, allowing an initial gate-repair pass when starting from failing commits, and permitting joint code and configuration edits while keeping its sequential execution workflow intact.

\section{Detailed Single-Run Observation Traces}
\label{app:obs_traces}

\begin{figure}[t]
\centering
\includegraphics[width=\linewidth]{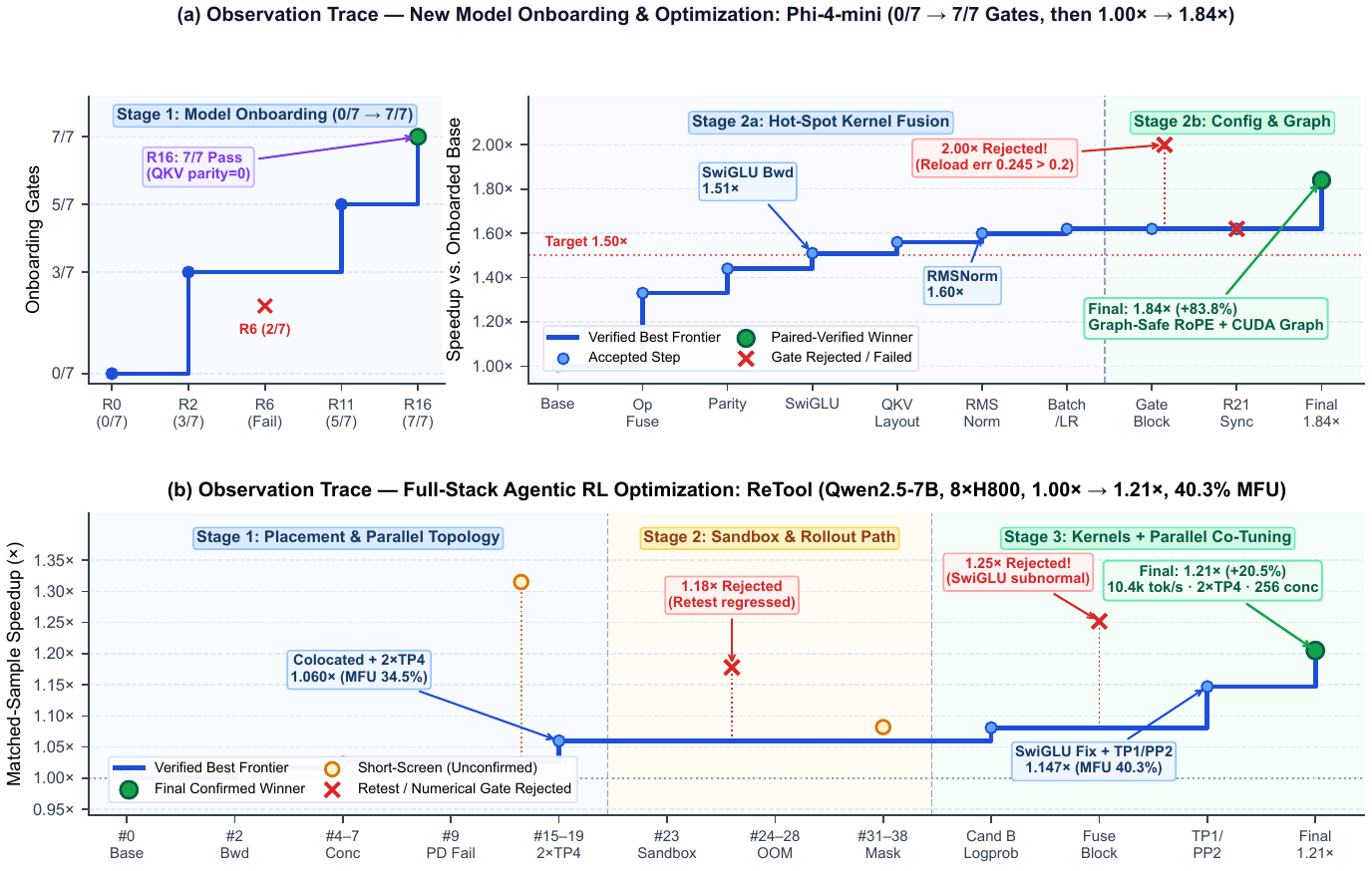}
\caption{\textbf{Standalone single-run observation traces.} \textbf{(a)} \texttt{Phi-4-mini} model onboarding ($0/7{\rightarrow}7/7$) and kernel/graph optimization ($1.84\times$). \textbf{(b)} \texttt{ReTool} full-stack RL optimization ($1.21\times$). Red crosses ($\times$) mark gate-rejected candidates.}
\label{fig:obs_traces}
\end{figure}

\begin{figure}[t]
\centering
\includegraphics[width=\linewidth]{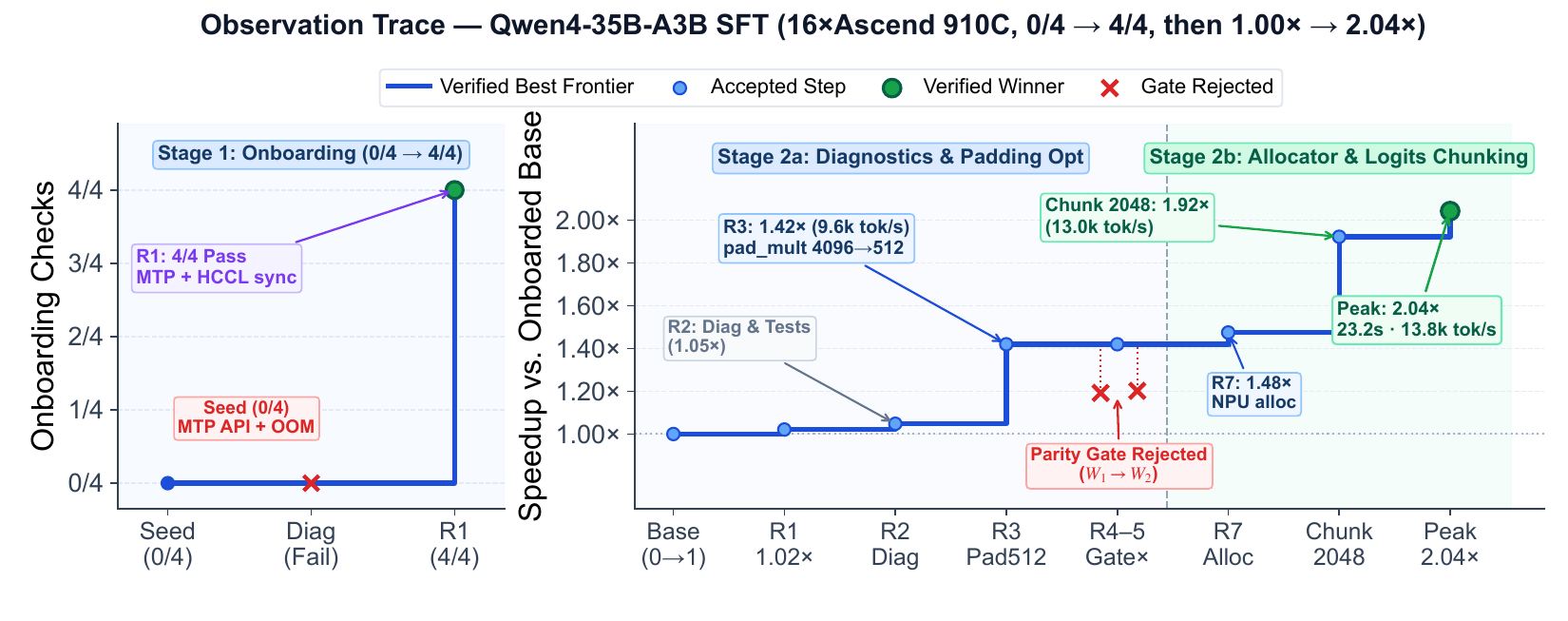}
\caption{\textbf{Observation Trace 3: Multi-node onboarding and optimization on \texttt{Qwen4-35B-A3B} SFT ($16{\times}\text{Ascend~910C}$, Cluster~C4).} \method\ clears four onboarding blockers ($0/4{\rightarrow}4/4$, left) and stacks padding, allocator, and chunked-logits optimizations to reach $2.04\times$ speedup (right), while parity gates reject two invalid candidates ($\times$).}
\label{fig:obs_trace_qwen4_npu}
\end{figure}

Distinct from the strictly matched fixed-budget comparisons in \Cref{sec:eval_main}, we provide three standalone single-run observation traces (\Cref{fig:obs_traces,fig:obs_trace_qwen4_npu})---spanning NVIDIA Hopper GPUs and Huawei Ascend~910C NPUs---to inspect the exact sequence of autonomous edits, stage transitions, and verification interceptions performed by \method\ without human intervention.

\paragraph{Observation Trace 1: New Model Onboarding \& Optimization on \texttt{Phi-4-mini} (\Cref{fig:obs_traces}a).}
Starting from a clean repository failing all seven onboarding checks ($0/7$), \method\ first enters \textbf{Stage~1 (Model Onboarding)} and systematically resolves weight-bridge mapping and HuggingFace forward parity (\texttt{R2}: $3/7$), fixes QKV input-gradient reduction (\texttt{R11}: $5/7$), and isolates a layer-0 tensor-parallel QKV mismatch (\texttt{R16}: $7/7$ gates passed with $0.0$ forward/update/TP2 error). Upon full gate satisfaction, the workflow automatically freezes the verified baseline ($1.00\times$) and transitions to \textbf{Stage~2a (Hot-Spot Kernel Fusion)}, stacking operator fusion ($1.33\times$), numerical-parity-verified SwiGLU backward fusion ($1.51\times$), QKV memory layout refinement ($1.56\times$), and RMSNorm reduction tuning ($1.60\times$). In \textbf{Stage~2b (Configuration \& CUDA Graph)}, the agent explores batch/LR co-tuning ($1.62\times$) and CUDA Graph capture: crucially, a superficially faster $2.00\times$ candidate ($3{,}093\,\text{tok/s}$) is \textbf{intercepted and rejected by the numerical gate} because its SGLang post-training reload error ($0.245$) exceeds the $0.2$ tolerance. After diagnosing a \texttt{R21} device-to-host synchronization blocker in CUDA Graph capture and introducing graph-safe RoPE, \method\ reaches a paired-verified \textbf{$1.84\times$ ($+83.8\%$)} final speedup with matched short- and long-run training loss ($0.7847 / 0.7282$).

\paragraph{Observation Trace 2: Full-Stack Agentic RL Optimization on \texttt{ReTool} (\Cref{fig:obs_traces}b).}
On the $8{\times}\text{H800}$ \texttt{ReTool} (\texttt{Qwen2.5-7B}) agentic RL workload, \method\ autonomously decomposes the run into three stages. In \textbf{Stage~1 (Placement \& Parallel Topology)}, the agent trims variable-length slicing backward overhead ($1.016\times$), sweeps rollout concurrency ($64{\rightarrow}256$, $1.026\times$), rejects disaggregated prefill/decode after detecting weight-sync RDMA timeouts, and confirms colocated training/rollout with dual \texttt{TP4} SGLang engines and sequence packing ($1.060\times$, $34.5\%$ MFU). In \textbf{Stage~2 (Sandbox \& Rollout Path)}, \method\ probes $128$-thread tool sandboxes and GPU-side suffix masking; a noisy $1.18\times$ first-pass candidate regresses during independent retesting and is automatically discarded. Finally, in \textbf{Stage~3 (Kernels + Parallel Co-Tuning)}, the agent introduces partitioned batch assembly and fused log-probability backward kernels ($1.081\times$). When an initial fused SwiGLU candidate achieves $1.25\times$ ($63.4\,\text{s}$) at the cost of subnormal floating-point errors, the \textbf{numerical gate blocks promotion}; the agent subsequently repairs SwiGLU numerical precision, shifts the actor to \texttt{TP1/PP2} ($1.147\times$, $40.3\%$ MFU), and combines vocabulary-mask slicing, short-response batching, and resident weights to deliver a paired-verified \textbf{$1.21\times$ ($+20.5\%$)} speedup ($9.04\,\text{samples/s}$, $10.4\text{k tok/s}$).

\paragraph{Observation Trace 3: Multi-Node Onboarding \& Optimization on \texttt{Qwen4-35B-A3B} SFT ($16{\times}\text{Ascend~910C}$, \Cref{fig:obs_trace_qwen4_npu}).}
To inspect a complete multi-node RSI run on Cluster~C4 ($16{\times}\text{Huawei Ascend~910C}$, \texttt{TP2/PP2/EP4}, 8-layer 512-expert MoE with frozen ViT+PLE and Multi-Token Prediction) under strict per-step parity gates ($|\Delta\mathcal{L}_{\mathrm{train}}|\le 0.005$, $|\Delta\mathcal{L}_{\mathrm{MTP}}|\le 0.006$, monotonic loss drop $\ge 0.5$, zero NaN), \method\ starts from a failing seed repository ($0/4$ checks), enters \textbf{Stage~1 (Model Onboarding)}, and autonomously diagnoses and patches four Ascend/HCCL/Megatron blockers in \texttt{R1}:
(i)~MTP tracker logging API compatibility in \texttt{chunked\_mtp\_loss.py};
(ii)~guarding zero-call \texttt{output\_layer} assertions behind verified chunked-MTP dispatch;
(iii)~inserting \texttt{stream.synchronize()} after HCCL \texttt{req.wait()} prior to \texttt{.tolist()} in \texttt{P2PCommunicator.\_communicate\_shapes} to eliminate uninitialized-shape $>1\,\text{EB}$ NPU OOMs; and
(iv)~tracker teardown compatibility.
This brings up full 16-NPU SFT with steady loss descent ($13.114{\rightarrow}8.983$; MTP loss $6.926{\rightarrow}2.675$; MTP acceptance $12.9\%{\rightarrow}54.8\%$) at $45.36\,\text{s/step}$ ($6{,}886\,\text{tok/s}$).
Transitioning to \textbf{Stage~2 (16-NPU System Optimization)}, \method\ instruments \texttt{packing\_metrics.py} to expose severe trailing padding waste at \texttt{TP2/CP1}. Lowering \texttt{--data-pad-size-multiplier} from $4096{\rightarrow}512$ reduces the per-pack padding quantum from $8192$ to $1024$ tokens while preserving exact sample partitions, immediately boosting throughput to \textbf{$1.42\times$} ($9{,}575\,\text{tok/s}$, $|\Delta\mathcal{L}_{\mathrm{train}}|=0.0021$).
During extended multi-branch exploration (\texttt{R4--R9}), two candidates exceeding the strict MTP loss tolerance ($|\Delta\mathcal{L}_{\mathrm{MTP}}|=0.0072$ and $0.0063 > 0.006$) are \textbf{intercepted and rejected by the numerical gate}, automatically triggering workflow self-evolution ($W_1{\rightarrow}W_2{\rightarrow}W_5$) that combines NPU expandable-segment allocation, kernel-cache localization ($1.48\times$), and chunked-logits tuning (\texttt{SFT\_LOGITS\_CHUNK\_SIZE} $1024{\rightarrow}2048$, $1.92\times$) to reach a clean-cluster verified peak of \textbf{$2.04\times$ ($+104.3\%$)} ($23.22\,\text{s/step}$, $13{,}782\,\text{tok/s}$, $|\Delta\mathcal{L}_{\mathrm{train}}|=0.0035 \le 0.005$).

\section{Trace Breakdown and Implementation Details}
\label{app:trace_tables}

\subsection{Infrastructure Optimization Ledger and Hot-Tuning Matrix}
\label{app:infra_ledger}

To complement the visual trajectories in \Cref{sec:eval,app:obs_traces}, \Cref{tab:trace_ledger} summarizes the concrete code patches, configuration shifts, verified outcomes, and gate interceptions across five flagship campaigns, and \Cref{tab:hottune_matrix} details the implementation contract of \method's multi-tier \texttt{Relax} hot-tuning control plane.

\begin{table}[t]
\centering
\caption{\textbf{Structured optimization ledger across flagship \method\ traces.} Each row summarizes the concrete stage progression, key autonomous modifications, verified end-to-end gain, and representative faulty candidates intercepted by verification gates.}
\label{tab:trace_ledger}
{\scriptsize
\setlength{\tabcolsep}{3.0pt}
\renewcommand{\arraystretch}{1.16}
\begin{tabular}{ll>{\raggedright\arraybackslash}p{4.15cm}l>{\raggedright\arraybackslash}p{3.35cm}}
\toprule
\textbf{Workload} & \textbf{Cluster} & \textbf{Key Autonomous Optimizations} & \textbf{Verified Gain} & \textbf{Gate Interceptions} \\
\midrule
\rowcolor{softbg}
\texttt{DAPO} RL & $8{\times}\text{H800}$ & Resident Megatron actor, idle ref-KL elision, Triton \texttt{exact\_swiglu} + fused log-prob/entropy, $4{\times}\text{TP2}$ SGLang & $1.34\times$ ($104.4\,\text{s}$, $46.8\%$ MFU) & OOM batch configs \& noisy single-run spikes rejected via paired retest \\
\texttt{ReTool} RL & $8{\times}\text{H800}$ & Colocated $2{\times}\text{TP4}$ LPM rollout, 128-worker async sandbox, block-7 recompute, fused SwiGLU/log-prob & $1.43\times$ ($106.8\,\text{s}$, $45.3\%$ MFU) & Blocked PD-split RDMA timeout, noisy $1.18\times$ retest, subnormal SwiGLU $1.25\times$ \\
\rowcolor{softbg}
\texttt{Clip-Cov} RL & $8{\times}\text{H20-141G}$ & Resident $8{\times}\text{TP1}$ SGLang + TP1 Megatron, idle ref-KL \& cache-flush elision, fused Clip-Cov Triton loss & $1.53\times$ ($13.55\text{k e2e tok/s}$) & Blocked 2 gradient-parity mismatches during chunked Triton fusion \\
\texttt{Phi-4-mini} & $8{\times}\text{H800}$ / H20-141G & $0/7{\rightarrow}7/7$ QKV/TP2 bridge fix; SwiGLU/RMSNorm/RoPE fusion, R21 D2H sync fix, CUDA Graph / colocation & $2.20\times$ RL ($54.8\%$ MFU); $1.84\times$ obs. & Blocked $2.00\times$ candidate (SGLang reload err $0.245 > 0.2$) \& R21 capture fail \\
\rowcolor{softbg}
\shortstack[l]{\texttt{Qwen4-35B-A3B}\\SFT} & $16{\times}\text{Ascend~910C}$ & $0/4{\rightarrow}4/4$ HCCL \texttt{stream.synchronize()} + MTP tracker fix; pad multiplier $4096{\rightarrow}512$, NPU alloc, chunked logits & $2.04\times$ ($23.2\,\text{s}$, $13.8\text{k tok/s}$) & Blocked 2 candidates exceeding MTP parity ($|\Delta\mathcal{L}_{\text{MTP}}|>0.006$) \\
\bottomrule
\end{tabular}}
\end{table}

\begin{table}[t]
\centering
\caption{\textbf{Implementation matrix of \method's multi-tier \texttt{Relax} hot-tuning control plane.} Explicitly distinguishes full-job restarts ($0$ across all tiers), worker/replica rebuilds, preserved state, CUDA Graph handling, measured transition latency, and exact rollback semantics.}
\label{tab:hottune_matrix}
{\scriptsize
\setlength{\tabcolsep}{3.4pt}
\renewcommand{\arraystretch}{1.16}
\begin{tabular}{l>{\raggedright\arraybackslash}p{2.7cm}>{\raggedright\arraybackslash}p{3.0cm}>{\raggedright\arraybackslash}p{2.35cm}l>{\raggedright\arraybackslash}p{3.2cm}}
\toprule
\textbf{Tier / Mode} & \textbf{Target Mutations} & \textbf{Preserved State \& Rebuilds} & \textbf{CUDA Graph} & \textbf{Latency} & \textbf{Rollback Semantics} \\
\midrule
\rowcolor{softbg}
Tier~1 (Online) & Rollout concurrency, chunked prefill, refill & Same SGLang workers \& weights ($0$ job/replica rebuilds) & Reuses existing captured graphs & $2.91\,\text{s}$ & Instant policy revert ($3.38\,\text{s}$); non-disruptive to live RL \\
Tier~2 (Hot-Tune) & Fixed-topology training ops (SwiGLU, CE loss) & Same training workers, weights \& optimizer states ($0$ rebuilds) & Warmup + sub-graph capture only & $8.49\,\text{s}$ & Pre-step: restore op + RNG \& replay batch; post-step: op revert only (no Adam unwind) \\
\rowcolor{softbg}
Tier~3 (Train) & Training TP/CP/EP layout switch & Job \& GPUs kept; reuse/rebuild worker group (CPU-offload may clear idle Adam) & Recaptured per target layout & Secs--tens of secs & Throughput-only benchmarking from identical initial weights \\
Tier~3 (Rollout) & SGLang \texttt{TP1}$\leftrightarrow$\texttt{TP2} topology switch & Job kept; drain requests, 2-batch replica rebuild \& weight resync & Captured per rebuilt replica & $167.4\,\text{s}$ (2-batch) & Partial-rollout failure recovery reverts inference pool ($3.38\,\text{s}$) \\
\bottomrule
\end{tabular}}
\end{table}

\subsection{Scenario Extension: Data-Centric RSI on \texttt{SQuAD} Closed-Book QA}
\label{app:data_rsi}

Beyond infrastructure and throughput optimization, we extend \method\ to \emph{data-centric RSI}, where the mutable surface is the synthetic training dataset construction and filtering pipeline rather than system kernels or runtime knobs.

\paragraph{Task Setup \& Blind-Feedback Isolation.}
The workload targets closed-book QA over $128$ SQuAD passages, synthesizing $4{,}096$ training QA pairs per round ($32$ QA pairs per passage) with a teacher model (\texttt{DeepSeek-V4.1}) to train a student model (\texttt{Qwen3-0.6B}) on \texttt{Relax}. Every candidate round retrains the student \emph{from scratch} starting from the identical base checkpoint $M_0$ under a matched SFT budget (no weight carry-over across rounds), ensuring that accuracy improvements come strictly from evolved data quality. To prevent test leakage, the orchestrator and teacher observe only aggregated blind feedback scores---never raw evaluation questions, ground-truth answers, or per-question model predictions.

\paragraph{Iterative Data Construction, Auditing \& Promotion Loop.}
As summarized in \Cref{tab:data_rsi_summary}, each Data-RSI round executes four guarded stages:
(1)~\textbf{Strategy Proposal \& Scope Review:} conditioned on parent-round passage scores, the teacher selects low-scoring passages to rewrite while reusing already verified passages;
(2)~\textbf{Parallel Synthesis, Hard Filtering \& Semantic Audit:} up to four passages are synthesized and audited concurrently under hard data-integrity constraints (exact $4{,}096$ QA count, normalized question deduplication, per-answer frequency caps, and passage-grounded answer spans), with automatic rework loops that repair factual distortions, expand truncated answer phrases, and replace near-duplicate questions (preserving validated drafts across plan revisions without ever bypassing semantic audit);
(3)~\textbf{Content-Addressed Registration \& Fresh Student SFT:} the finalized 4,096-QA snapshot is frozen and verified prior to launching \texttt{Qwen3-0.6B} SFT on \texttt{Relax}; and
(4)~\textbf{Reload-Confirmed Promotion Gate:} any candidate that beats the current best feedback F1 undergoes an independent weight-reload re-evaluation before promotion, rejecting noisy or non-reproducible gains.
Across controlled head-to-head runs (\Cref{tab:main_results}), this closed loop lifts \texttt{Qwen3-0.6B} closed-book accuracy from $5.66\%$ to \textbf{36.92\% Val F1} (\textbf{6.52$\times$}, \textbf{2.00$\times$} faster TTT), outperforming \texttt{Codex(/goal)} ($33.71\%$) and adapted \texttt{InfraRSI} ($26.65\%$).

\begin{table}[t]
\centering
\caption{\textbf{Data-centric RSI execution loop and quality-gate mechanisms on \texttt{SQuAD} closed-book QA.}}
\label{tab:data_rsi_summary}
{\scriptsize
\setlength{\tabcolsep}{3.6pt}
\renewcommand{\arraystretch}{1.18}
\begin{tabular}{l>{\raggedright\arraybackslash}p{4.35cm}>{\raggedright\arraybackslash}p{4.35cm}>{\raggedright\arraybackslash}p{3.90cm}}
\toprule
\textbf{Loop Stage} & \textbf{Autonomous Action} & \textbf{Enforced Gate / Constraint} & \textbf{Representative Audit / Outcome} \\
\midrule
\rowcolor{softbg}
1. Strategy \& Scope & Diagnose weak passages from blind aggregated scores; choose rewrite vs.\ reuse split & Scope feasibility check; zero access to raw eval questions or answers & Selective rewrite of zero-F1 passages while preserving high-scoring parent passages \\
2. Synthesis \& Audit & Parallel per-passage QA generation, semantic auditing, and targeted rework/supplementation & Exact $4{,}096$ quota, normalized dedup, answer-cap ($\le 3$--$4$), passage-grounded spans & Repaired factual distortion, completed truncated spans, replaced 12 near-duplicate QAs \\
\rowcolor{softbg}
3. Freeze \& Retrain & Register content-addressed dataset snapshot; launch fresh \texttt{Qwen3-0.6B} SFT from $M_0$ & Pre-training snapshot checksum match; matched SFT step budget on \texttt{Relax} & Isolates pure data-quality gains with zero weight carry-over across rounds \\
4. Blind Eval \& Gate & Evaluate closed-book Val F1; run independent weight-reload confirmation on new bests & Strict monotonic F1 improvement across both initial eval and reload confirmation & Lifts Val F1 $5.66\%{\rightarrow}36.92\%$ ($6.52\times$) vs.\ \texttt{Codex(/goal)} $33.71\%$, \texttt{InfraRSI} $26.65\%$ \\
\bottomrule
\end{tabular}}
\end{table}

\section{Analytical Formulation of Workflow Evolution and Parallel Scheduling}
\label{app:theory}

\subsection{Workflow Self-Evolution and Stage-Adaptive Fan-Out}
At round $t$, let workflow $W_t$ produce $K_t$ candidate proposals with empirical verification pass probability $p_{\text{pass}}(W_t)$, expected metric gain conditioned on passing $\Delta \mathcal{M}(W_t) = \mathbb{E}[\max(0, \mathcal{M}(\theta') - \mathcal{M}(\theta_t)) \mid \text{pass}]$, and round wall-clock duration $T_{\text{round}}(W_t)$. We define the expected optimization yield per unit wall time as:
\begin{equation}
  Y(W_t) = \frac{p_{\text{pass}}(W_t)\cdot \Delta \mathcal{M}(W_t)}{T_{\text{round}}(W_t)}.
\label{eq:wf_yield}
\end{equation}
When the workflow evolver proposes a structural mutation $W_{t+1} = \mathcal{E}(W_t, \mathbf{\Psi}_t, \mathcal{B}_t)$ conditioned on execution telemetry $\mathbf{\Psi}_t$ and persistent memory $\mathcal{B}_t$, \method\ enforces a guarded monotonic rollback criterion: if the realized empirical yield $\widehat{Y}(W_{t+1}) < (1 - \tau)\,\widehat{Y}(W^*)$ (or if red-line gate pass rate regresses), the controller reverts to the highest-yield prior topology $W^* = \arg\max_{j \le t} \widehat{Y}(W_j)$.

This formulation directly explains why \textbf{stage-adaptive fan-out $K_t$} strictly dominates any fixed parallelism $K$:
\begin{itemize}[leftmargin=1.5em,itemsep=2pt,topsep=2pt]
  \item \textbf{Onboarding / Broken-Gate Regime ($p_{\text{pass}} \approx 0$):} When baseline gates fail, launching $K>1$ parallel branches incurs $K\times$ redundant LLM traceback tokens and GPU probe contention with near-zero marginal pass probability. Contracting to $K_t = 1$ minimizes cost-per-fix until $V_{\text{hard}}(\theta)=1$.
  \item \textbf{Post-Gate Exploration Regime ($p_{\text{pass}} > 0$):} Once baseline parity holds, partitioning $K_t$ specialists across disjoint module scopes $\{S_1, \dots, S_{K_t}\}$ ($S_i \cap S_j = \emptyset$) yields near-additive composition gain $\Delta \mathcal{M} \approx \sum_{i} p_i \Delta \mathcal{M}_i$ while keeping $T_{\text{round}}$ bounded by GPU verification time rather than $K_t \cdot T_{\text{llm}}$.
\end{itemize}

\subsection{Asynchronous Overlap Bound and Conflict-Free Composition}
\paragraph{GPU Duty-Cycle Improvement.}
Let $T_{\text{llm}}$ denote the per-candidate LLM diagnosis and synthesis latency, $T_{\text{gpu}}$ the multi-GPU verification duration, and $\delta_{\text{handoff}}$ the queue-to-GPU dispatch overhead ($\sim 1$--$2\,\text{s}$). Under serial whole-node locking (\texttt{InfraRSI}, \texttt{Codex}), the steady-state GPU duty cycle is:
\begin{equation}
  \eta_{\text{serial}} = \frac{T_{\text{gpu}}}{T_{\text{llm}} + T_{\text{gpu}}}.
\label{eq:duty_serial}
\end{equation}
In \method's producer--consumer pipeline with $K_t$ asynchronous specialist agents overlapping synthesis with GPU execution, the GPU queue remains saturated whenever the aggregate synthesis rate meets or exceeds the GPU consumption rate ($K_t / T_{\text{llm}} \ge 1 / T_{\text{gpu}}$), raising steady-state GPU duty cycle to:
\begin{equation}
  \eta_{\text{async}} = \frac{T_{\text{gpu}}}{\max\!\left(T_{\text{gpu}} + \delta_{\text{handoff}},\; T_{\text{llm}} / K_t\right)}
  \;\xrightarrow{\;K_t T_{\text{gpu}} \ge T_{\text{llm}}\;}\;
  \frac{T_{\text{gpu}}}{T_{\text{gpu}} + \delta_{\text{handoff}}}.
\label{eq:duty_async}
\end{equation}
Because $\delta_{\text{handoff}} \ll T_{\text{llm}}$ ($1$--$2\,\text{s}$ vs.\ $35$--$100\,\text{s}$), \Cref{eq:duty_async} eliminates serial reasoning bubbles and sustains $>94\%$ hardware duty cycle.

\paragraph{Conflict-Free Multi-Branch Composition as MWIS.}
Let $B_t$ be the set of probe-passing candidate branches in round $t$, each associated with a verified probe gain $w(b) > 0$ and a touched file/hunk set $\mathcal{F}(b)$. We construct the undirected edit-conflict graph $H_t = (B_t, E_{\text{conflict}})$, where $(b_i, b_j) \in E_{\text{conflict}}$ iff $\mathcal{F}(b_i)$ and $\mathcal{F}(b_j)$ exhibit non-orthogonal file/hunk overlap. Conflict-free composition selects the highest-yield mutually orthogonal subset $I^* \subseteq B_t$ by solving the Maximum-Weight Independent Set (MWIS) problem:
\begin{equation}
  I^* = \arg\max_{I \subseteq B_t} \sum_{b \in I} w(b)
  \qquad \text{s.t.}\;\; (b_i, b_j) \notin E_{\text{conflict}}\;\;\forall\, b_i, b_j \in I.
\label{eq:mwis}
\end{equation}
Crucially, closing the telemetry loop ($\mathbf{\Psi}_t \rightarrow W_{t+1}$) ensures that whenever pairwise conflict density $\gamma_{\text{conflict}} = |E_{\text{conflict}}| / \binom{|B_t|}{2} > 0$, the workflow evolver partitions subsequent specialists into disjoint scopes $S_i \cap S_j = \emptyset$, driving $|E_{\text{conflict}}| \to 0$ so that $I^* \to B_t$ (all verified winners compose cleanly in a single full-node verification pass).

\end{document}